\documentclass[10pt,twocolumn,letterpaper]{article}

\usepackage[pagenumbers]{cvpr}      
\usepackage{xspace}
\usepackage{tabularx}
\usepackage[percent]{overpic}
\usepackage{pifont}  
\definecolor{markgreen}{HTML}{1A8A3A}
\definecolor{markred}{HTML}{C62828}
\newcommand{\cmark}{\textcolor{markgreen}{\ding{51}}}
\newcommand{\xmark}{\textcolor{markred}{\ding{55}}}
\newcommand{\pmark}{\textcolor{markgreen}{(\ding{51})}} 
\newcommand{\namark}{--}
\newcommand{\hd}[1]{\begin{tabular}[b]{@{}c@{}}#1\end{tabular}}  
\usepackage{amsmath}
\usepackage{microtype}
\renewcommand{\paragraph}[1]{\smallskip\noindent\textbf{#1}\ }  

\newcommand{\grw}{GRW\xspace}                         
\newcommand{\gd}{gesture detection\xspace}           
\newcommand{\Gd}{Gesture detection\xspace}
\newcommand{\seamless}{Seamless Interaction\xspace}
\newcommand{\beat}{BEAT2\xspace}
\newcommand{\smplx}{SMPL-X\xspace}
\newcommand{\rwa}{right-word accuracy\xspace}          
\newcommand{\Rwa}{Right-word accuracy\xspace}
\newcommand{\adj}{adjusted score\xspace}               
\usepackage{tcolorbox}
\tcbuselibrary{breakable}
\definecolor{promptbox}{HTML}{1F6FB2}
\newcommand{\exbox}[3]{%
  \begin{tcolorbox}[breakable, before skip=0.3cm, after skip=0.3cm, middle=0.1cm,
      top=0.15cm, bottom=0.15cm, colframe=#1, colback=#1!12,
      left=4pt, right=4pt, boxrule=0.7pt]
  \small\raggedright\noindent{\bfseries\color{#1}#2}\\[3pt]
  #3
  \end{tcolorbox}%
}
\usepackage{booktabs}
\usepackage{tabularx}
\usepackage{amsmath}
\usepackage{microtype}
\definecolor{cvprblue}{rgb}{0.21,0.49,0.74}
\renewcommand{\paragraph}[1]{\smallskip\noindent\textbf{#1}\ }  
\makeatletter
\patchcmd{\@maketitle}{\vspace*{24pt}}{\vspace*{8pt}}{}{\PackageWarning{main}{title gap patch failed}}
\makeatother

\usepackage[pagebackref,breaklinks,colorlinks,allcolors=cvprblue]{hyperref}

\def\confName{CVPR}
\def\confYear{2027}
\makeatletter
\def\abstract{\centerline{\large\bf Abstract}\vspace*{4pt}\noindent\it\ignorespaces}
\makeatother
\title{Moving Without Meaning: Benchmarking Semantic Expressiveness in Co-Speech Gesture Generation}
\author{Viswonathan Manoranjan$^{1}$ \quad Haolan Xu$^{1}$ \quad Jie Zhu$^{1}$ \quad Yifei Huang$^{2}$ \quad Keli Cheng$^{2}$\\
Lei Wang$^{2}$ \quad Ning Bi$^{2}$ \quad Xiaoming Liu$^{1}$\\[4pt]
{\small $^{1}$University of North Carolina at Chapel Hill \qquad $^{2}$Qualcomm Technologies Inc}
}

\begin{document}
\twocolumn[{%
\renewcommand\twocolumn[1][]{#1}%
\maketitle
\vspace{-2.5em}
\begin{center}
\includegraphics[width=\textwidth]{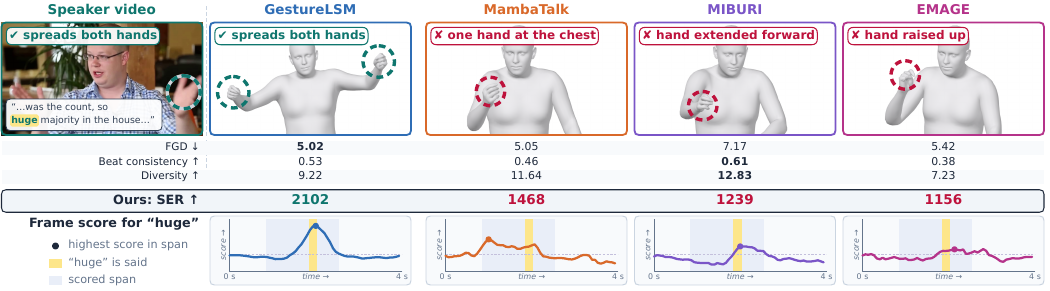}
\captionof{figure}{\textbf{Current metrics do not measure whether generated gestures show the meaning of a word.} The speaker says ``huge'' and spreads both hands, and only GestureLSM does too. Our judge scores every frame for the word, and SER compares this score with human references, where 1500 is a typical human gesture. Beat consistency and diversity favor MIBURI. Frames show each clip's best moment. }
\label{fig:teaser}
\end{center}
}]
\begin{abstract}
Co-speech 3D gesture generators now animate characters in film, games, and virtual agents. They produce natural motion that follows the rhythm of speech. However, they rarely produce meaningful gestures that show what the speech means. Moreover, current benchmarks measure only rhythm and realism, and none evaluate whether a gesture shows a word's meaning. Additionally, measuring how clearly a gesture shows a word has several challenges. People gesture for the same word in many forms, and some show it more clearly than others. A single ground-truth pose cannot capture this range. We introduce a benchmark that grades how clearly a generated gesture shows a word, compared with how people gesture for it. Our judge is trained on word-level gesture labels from three datasets and scores how well a clip shows a marked word in its sentence. It then compares a generated clip's score with those of people who gesture for the same word. The comparison gives the Semantic Expressiveness Rating (SER), an Elo-style scale where a typical human gesture scores 1500. Our results show that the judge tells which word a held-out human gesture shows, while existing scorers stay near chance. Lastly, we benchmark ten recent generators and find that generating semantically expressive gestures remains challenging. Qualitative results and the leaderboard are on our \href{https://moving-without-meaning.github.io}{project page}.
\end{abstract}
    
\section{Introduction}
\label{sec:intro}

\begin{figure*}[t]
\centering
\includegraphics[width=\textwidth]{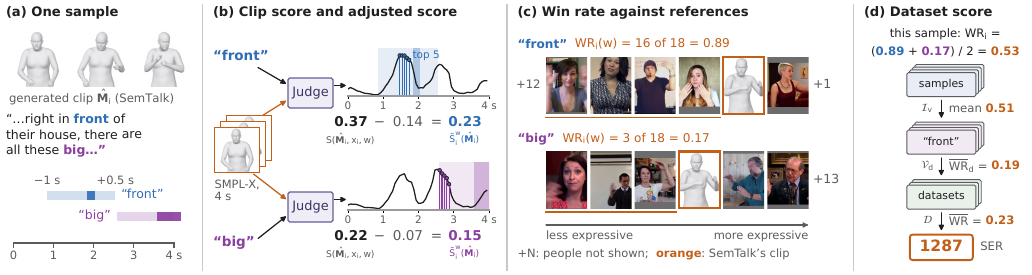}
\caption{\textbf{Overview of the benchmark on one sample}, with a clip generated by SemTalk~\cite{zhang_semtalk_2025}. (a)~Each word of the sample with enough references is scored in its span, from 1\,s before to 0.5\,s after the word. (b)~The judge scores the generated clip $\hat{\mathbf{M}}_i$ on each word. The mean of its five highest frame scores, minus its mean score on 40 unrelated words, gives the \adj{} $\tilde{S}$. (c)~The win rate $\mathrm{WR}_i(w)$ is the share of references, people gesturing for the word, that the clip beats. (d)~We average over samples, words and datasets and convert the result to SER.}
\label{fig:method}
\end{figure*}

Co-speech 3D gesture generators now animate characters in film, games, virtual spaces and social robots~\cite{nyatsanga_comprehensive_2023}. Large datasets and open challenges also target virtual agents that talk with people~\cite{agrawal_seamless_2025,nagy_genea_2026}. As more people talk with such agents, their gestures need to be meaningful, and not only natural. This matters because gestures help listeners understand more of what is said. A meta-analysis found that listeners understood speech better with gestures than without them (Cohen's $d = 0.61$)\footnote{Cohen's $d$ is the difference between two group means in units of their pooled standard deviation. By convention, $d = 0.5$ is a medium and $d = 0.8$ a large effect, so gestures have a medium effect on comprehension.}~\cite{dargue_when_2019}.

Gestures here are the hand and arm movements that accompany speech, and only some kinds of them help. Iconic gestures depict the content of speech, such as spreading the hands apart for ``large'', and improve comprehension ($d = 0.66$). Metaphoric gestures depict abstract ideas and have an even larger effect ($d = 1.41$). Beat gestures instead only follow the rhythm of speech and have no significant effect ($d = 0.20$). Generators should therefore produce semantic gestures that show the meaning of specific words~\cite{mcneill_hand_1996,kendon_gesture_2004}.

It is equally important that benchmarks measure whether generated gestures carry this meaning. Several recent generators claim to produce semantic gestures, through semantic emphasis or the retrieval of gestures for selected words~\cite{zhang_semtalk_2025,mughal_retrieving_2025,zhang_semantic_2024}. However, current benchmarks such as \beat~\cite{avidan_beat_2022,liu_emage_2024} mainly measure rhythm and realism, using Fr\'echet Gesture Distance (FGD)~\cite{yoon_speech_2020}, beat consistency and diversity. Semantic-Relevant Gesture Recall (SRGR)~\cite{avidan_beat_2022} comes closest to meaning, but it compares the generated pose with the speaker's original pose, so the same meaning in a different form gets no credit. The Semantic Score~\cite{ao_gesturediffuclip_2023} compares motion and transcript in a learned embedding space, but it does not agree with human ratings~\cite{milkin_perceptually_2026}.

As a result, meaning is still tested only with user studies. In the 2026 GENEA challenge, raters chose the transcript that matched a gesture. They were correct for 79\% of recorded human gestures, but almost no submitted system produced semantically expressive motion~\cite{nagy_genea_2026}. So people can judge the meaning of generated gestures, but such studies are costly, must be rerun for every new model, and cannot be compared across studies, as the raters differ~\cite{kucherenko__evaluating_2024,nagy_towards_2024}. An automatic judge would let every new generator be tested on a common axis. Such a judge has to read what a gesture shows, rather than how closely it matches one recorded pose, and compare generated motion with how people usually gesture for the same word.

To address this, we propose Semantic Expressiveness Rating (SER), a metric of how clearly generated 3D gestures show the meaning of a word (Fig.~\ref{fig:method}). We train a judge that scores the \emph{semantic expressiveness} of a motion clip, \ie, how well it shows a marked word in its sentence (Fig.~\ref{fig:judge}), on three datasets with word-level gesture labels, \grw~\cite{hegde_recognizing_2026}, \seamless~\cite{agrawal_seamless_2025} and \beat~\cite{liu_emage_2024}. We then compare a generated clip's score on each word with the scores of held-out human references, who gesture for the same word. SER converts the share of references that the clip beats into an Elo-style rating, on which a typical human gesture scores 1500. Our results show that the judge picks the human gesture for the marked word over a gesture for another word in up to 83.1\% of cases, while existing scorers stay close to chance. Additionally, SER drops when we shrink real gestures, mix them with a gesture for another word or shift them in time, and rises when we blend a reference gesture for the word into a generated clip.

We test ten generators on 2,148 samples from three datasets and find that all of them score far below human motion, up to 260 SER below the ground-truth motion. Generators that target semantic gestures, such as RAG-Gesture~\cite{mughal_retrieving_2025} and SemTalk~\cite{zhang_semtalk_2025}, rank highest, but they also remain well below human motion. Overall, SER shows that semantic gesture generation remains challenging for current generators, and current benchmarks do not reveal this gap. (Fig.~\ref{fig:teaser}). In summary, our contributions are:
\begin{itemize}[noitemsep, topsep=2pt, leftmargin=1em]
  \item A robust judge that recognizes the marked word in held-out 3D motion, where existing scorers stay close to chance (Secs.~\ref{sec:method:judge} and~\ref{sec:exp:judge}).
  \item \textbf{SER}, an Elo-style rating of a generated clip against human references for the same word (Secs.~\ref{sec:method:refs} and~\ref{sec:method:ser}).
  \item A reproducible benchmark of 2,148 samples from three datasets, evaluating ten recent generators (Sec.~\ref{sec:rq3}).
\end{itemize}
\begin{table*}[t]
    \centering
    \footnotesize
    \setlength{\tabcolsep}{1.6pt}
    \begin{tabular}{@{}lllcccccr@{}}
    \toprule
    Evaluation & Measures & Compared with & \hd{Speech\\meaning} & \hd{Human\\anchors} & \hd{Auto-\\matic} & \hd{Unseen\\speakers} & \hd{Vali-\\dated} & Samples \\
    \midrule
    FGD~\cite{yoon_speech_2020} & motion realism & real motion set & \xmark & \xmark & \cmark & \xmark & \pmark & \namark \\
    MotionCritic~\cite{wang_aligning_2025} & motion quality & no reference & \xmark & \xmark & \cmark & \namark & \cmark & \namark \\
    SRGR~\cite{avidan_beat_2022} & pose fit to speaker & speaker's own motion & \xmark & \xmark & \cmark & \xmark & \xmark & \namark \\
    SGP~\cite{milkin_perceptually_2026} & semantic gesture retained & speaker's labels & \cmark & \xmark & \cmark & \xmark & \pmark & 15 \\
    Semantic Score~\cite{ao_gesturediffuclip_2023} & semantic fit to transcript & transcript embedding & \cmark & \xmark & \cmark & \xmark & \xmark & \namark \\
    GENEA 2022/23~\cite{kucherenko__evaluating_2024} & realism, fit to speech & mismatched speech & \xmark & \cmark & \xmark & \xmark & \namark & 48 \\
    GENEA 2026~\cite{nagy_genea_2026} & semantic fit to transcript & mismatched transcript & \cmark & \cmark & \xmark & \xmark & \namark & 257 \\
    \midrule
    \textbf{SER (ours)} & \textbf{semantic fit to transcript} & \textbf{human gestures per word} & \cmark & \cmark & \cmark & \cmark & \cmark & \textbf{2,148} \\ 
    \bottomrule
    \end{tabular}
    \caption{\textbf{Existing gesture evaluations compared with SER.} Only SER judges meaning automatically, against human gestures for the same word. \emph{Speech meaning}: judges whether the gesture fits what is said, not only rhythm or quality. \emph{Human anchors}: reports what a real person scores with a wrong or missing gesture. \emph{Unseen speakers}: tests generators on speakers absent from their training data. Our samples cover 221 words. Brackets: validated for human-likeness only (FGD~\cite{kucherenko__evaluating_2024}) or weakly (SGP, $\rho = 0.39$). --: not applicable.}
\label{tab:compare}
\end{table*}
\section{Related Work}
\label{sec:related}

\paragraph{Generating gestures.} Most recent co-speech gesture generators are trained on \beat~\cite{avidan_beat_2022,liu_emage_2024} and improve rhythm, realism and speed~\cite{liu_disco_2022,liu_emage_2024,xu_mambatalk_2024,chen_enabling_2024,liu_gesturelsm_2025,zhang_streamtalk_2026,mughal_miburi_2026}, but they mostly produce beat gestures~\cite{mughal_retrieving_2025,liu_semges_2025}. Other generators target semantic gestures explicitly. They learn semantics from the transcript or the speech~\cite{kucherenko_gesticulator_2020,liang_seeg_2022,zhi_livelyspeaker_2023,ao_gesturediffuclip_2023,liu_semges_2025}, or insert gestures from a gesture library~\cite{zhang_semantic_2024,rosenthal_signature_2026}, by retrieval~\cite{mughal_retrieving_2025} or with a learned frame-level score~\cite{zhang_semtalk_2025}. Each method reports semantic gains with its own metric and user study. Thus, the improvements cannot be compared across methods. Our benchmark scores generators on a unified scale and finds that recent generators that target semantic gestures score close to the no-gesture floor.

\paragraph{Evaluating gestures.} Generated gestures are mainly evaluated with FGD~\cite{yoon_speech_2020}, beat consistency~\cite{liu_learning_2022} and diversity, which do not read the words. SRGR~\cite{avidan_beat_2022} compares the generated pose with the speaker's own pose. The Semantic Score~\cite{ao_gesturediffuclip_2023,zhang_semantic_2024} compares the motion with a transcript embedding, but has no significant association with human ratings~\cite{milkin_perceptually_2026}, and Semantic Gesture Preservation (SGP) from the same study only checks that a gesture is present where the speaker gestured. Human studies thus remain the source of truth. The GENEA challenges rate many generators on matched and mismatched speech~\cite{kucherenko__evaluating_2024,nagy_towards_2024}, and in 2026 added a task in which raters match a gesture to its transcript~\cite{nagy_genea_2026}. However, such studies must be repeated for every new generator.  To overcome this cost, MotionCritic learns which of two motions people prefer~\cite{wang_aligning_2025}, but it rates quality, not meaning. Our benchmark instead compares the meaning of a generated gesture automatically against held-out human gestures for the same word across datasets.

Text--motion models such as TMR~\cite{petrovich_tmr_2023,guo_generating_2022} and MotionCLIP~\cite{tevet_motionclip_2022,radford_learning_2021} score a clip by its similarity to a text, but transfer poorly between motion--text datasets~\cite{bensabath_cross-dataset_2024} and overemphasize low-level kinematics on gestures~\cite{suresh_semantic_2026}. CLIPScore~\cite{hessel_clipscore_2021}, X-CLIP~\cite{ni_expanding_2022} and prompted vision-language models~\cite{wang_qwen2-vl_2024,zheng_judging_2023} score renders of the motion. None of them is trained to tell gestures for different words apart, and all stay close to chance on this task (Sec.~\ref{sec:exp:judge}). Our judge is trained on word-level gesture labels and reaches 83.1\% on \rwa. Tab.~\ref{tab:compare} compares these evaluations with ours.

\paragraph{Gesture data with word-level labels.} Prior corpora label iconic, metaphoric and deictic gestures~\cite{mcneill_hand_1996} in speech. SaGA~\cite{lucking_data-based_2013} and Semantic Gesticulator~\cite{zhang_semantic_2024} label such gestures, but both corpora are small. BEAT adds frame-level semantic relevance labels to motion capture~\cite{avidan_beat_2022}, but 83\% of its gestures in a four-hour subset score low. \grw labels about 17k semantic gestures in in-the-wild videos for 155 words~\cite{hegde_recognizing_2026}, and in \seamless, participants make gestures for words of interest in a gesture game~\cite{agrawal_seamless_2025}, which GENEA 2026 uses for its semantic task~\cite{nagy_genea_2026}. Prior work uses these labels to recognize gestures in video or to train generators. We reconstruct \grw as \smplx motion and use the labels of all three datasets to build a 2,148-sample benchmark for generated gestures.

\section{Benchmark}
\label{sec:method}

\subsection{Overview}
\label{sec:method:overview}
\label{sec:method:design}

We measure the \emph{semantic expressiveness} of a generated gesture, \ie, how well a clip shows the meaning of a word compared with how people gesture for that word. A low score does not mean that a gesture is wrong, but that it is less expressive than most human gestures for the word. We first describe the three datasets with word-level gesture labels (Sec.~\ref{sec:method:data}). We then train a judge that scores how well a clip shows the labelled word of a sample (Sec.~\ref{sec:method:judge}). Finally, we compare a generated clip's score with those of held-out human gestures for the same word, and convert the share of these references that it beats into the Semantic Expressiveness Rating (SER, Sec.~\ref{sec:method:ser}).

\subsection{Data}
\label{sec:method:data}

We use three datasets with word-level labels for semantic gestures. A \emph{sample} is a 4-s stretch of recorded speech with its audio, its transcript $x$ and the speaker's own 3D motion, the \emph{ground-truth motion}, in which the speaker gestures for one labelled word $w$ of $x$, the \emph{marked word}, \eg, ``front'' in ``and right in front of their house, there are all these big\ldots'' (Fig.~\ref{fig:method}). \grw~\cite{hegde_recognizing_2026} has YouTube videos in the wild, in which annotators marked for 155 words whether and when the speaker gestures for the word. It also has clips of the word said without a gesture. In \seamless~\cite{agrawal_seamless_2025}, participants in studio conversations act out a highlighted word. \beat~\cite{liu_emage_2024} is motion capture, in which annotators label each gesture with its type and the word it goes with. We keep its deictic, iconic and metaphoric gestures, and leave out its speaker 2, since all generators reproduce this speaker's motion. We hold out \grw videos, \seamless participants and \beat recordings for testing, and train the judge on the remaining 11,785 \grw clips with a gesture and 5,483 without, 10,276 \seamless clips and 12,424 \beat clips. The test clips give the 2,148 benchmark samples (Sec.~\ref{sec:method:refs}). Each marked word occurs in at least 3 samples, so that a word's score does not depend on a single sentence.

We reconstruct \grw clips as \smplx motion~\cite{pavlakos_expressive_2019}, with the body from Multi-HMR~\cite{baradel_multi-hmr_2024} and the hands from HaMeR~\cite{pavlakos_reconstructing_2024}. \seamless provides SMPL-H motion from HMR~2.0~\cite{goel_humans_2023} and HaMeR. For all three datasets, the judge sees the rotations of 44 upper-body and finger joints and their velocities, at 15 frames per second. It sees no jaw or facial motion, so it cannot read the word from the lips, and our renders keep the face still.

\subsection{Judge}
\label{sec:method:judge}

\begin{figure}[t]
\centering
\includegraphics[width=\columnwidth]{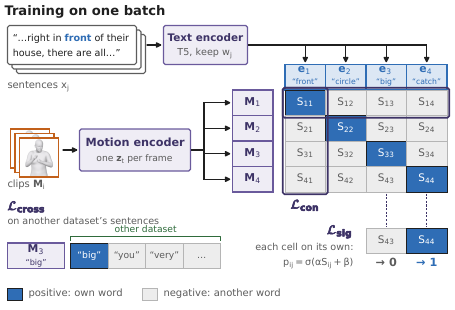}
\caption{\textbf{One training batch of the judge} (schematic). T5 encodes each sentence $x_j$ into the vector $\mathbf{e}_j$ of its marked word, and the motion encoder turns each frame of a clip $\mathbf{M}_i$ into $\mathbf{z}_t$. Every clip is scored on every sentence, and its own sentence is the positive. $\mathcal{L}_{con}$ compares scores along a row and a column, $\mathcal{L}_{sig}$ maps each cell to a match probability, and $\mathcal{L}_{cross}$ scores a clip on another dataset's sentences.}
\label{fig:judge}
\end{figure}

The judge gives any motion clip $\mathbf{M}$, generated or human, a score $S(\mathbf{M}, x, w)$ for how well it shows the marked word $w$ in its sentence $x$. It must tell gestures for different words apart and give a low score when no gesture shows the word. Its scores should also be comparable across datasets.

\paragraph{Encoders.} The judge encodes the motion frame by frame and the marked word within its sentence (Fig.~\ref{fig:judge}). The motion encoder is a temporal convolutional network~\cite{lea_temporal_2017} with six dilated residual layers and 512 channels. It outputs one vector $\mathbf{z}_t$ per frame $t$ from up to 4.2\,s of motion on either side. We pretrain it to reconstruct masked spans of the training motion, similar to a masked autoencoder~\cite{he_masked_2022}. A larger transformer encoder does not do better (App.~\ref{app:encoder}). The text encoder is T5-base~\cite{raffel_exploring_2020}, of which we tune only the top four layers. It encodes the marked word as one vector $\mathbf{e}$ in the context of its sentence.

The frame score $s(\mathbf{z}_t, \mathbf{e})$ is the cosine similarity of the two vectors. The clip score $S$ is the mean of the five highest frame scores in a span around the word (Sec.~\ref{sec:method:scoring}), so that it reflects the most semantically expressive frames. In training, we use a soft maximum so that every frame receives a gradient.

\paragraph{Contrastive loss.} To tell gestures for different words apart, we train the judge to pick the right sentence for a clip. For a training clip $\mathbf{M}_i$ with sentence $x_i$ and marked word $w_i$, this sentence is the \emph{positive}. The \emph{negatives} $\mathcal{N}_i$ are the sentences of the other clips in the batch that mark a different word (Fig.~\ref{fig:judge}). We leave out sentences that mark the same word, since they may fit the clip just as well.

With $S_{ij} = S(\mathbf{M}_i, x_j, w_j)$ and candidates $\mathcal{C}_i = \{i\} \cup \mathcal{N}_i$, the contrastive loss~\cite{oord_representation_2019,radford_learning_2021} asks which sentence fits a clip,
\begin{equation}
\mathcal{L}_{\text{m}\rightarrow\text{x}} = -\log \frac{e^{S_{ii}/\tau}}{\sum_{j \in \mathcal{C}_i} e^{S_{ij}/\tau}},
\label{eq:con}
\end{equation}
where $\tau = 0.05$ is a temperature. The loss $\mathcal{L}_{\text{x}\rightarrow\text{m}}$ asks the reverse, which clip matches a sentence, and uses $S_{ji}$ in the sum. Both are averaged over the batch and combined as
\begin{equation}
\mathcal{L}_{\text{con}} = \mathcal{L}_{\text{m}\rightarrow\text{x}} + \lambda \mathcal{L}_{\text{x}\rightarrow\text{m}},
\label{eq:conboth}
\end{equation}
with $\lambda = 0.5$.

\paragraph{Sigmoid loss.} The contrastive loss is only relative. Thus, a clip without a meaningful gesture can get a low loss, as long as its negatives fit the word even worse. We therefore add a sigmoid loss~\cite{zhai_sigmoid_2023}, which decides for each pair on its own whether the clip matches the sentence. It maps each score to a match probability $p_{ij} = \sigma(\alpha S_{ij} + \beta)$, where the learned scale $\alpha > 0$ and bias $\beta$ set the score above which a clip counts as a match. A binary cross-entropy pushes it towards 1 for the positive and 0 for the negatives,
\begin{equation}
\mathcal{L}_{\text{sig}} = -\log p_{ii} - \frac{1}{|\mathcal{N}_i|} \sum_{j \in \mathcal{N}_i} \log (1 - p_{ij}).
\label{eq:sig}
\end{equation}

Since this loss judges each pair alone, we also add clips where the speaker says the word without a gesture (25\% as many as clips with a gesture). As negatives for their own sentences in Eq.~\eqref{eq:sig}, they teach the judge that a match needs a gesture, not just the word.

\paragraph{Negatives and shared words.} Each dataset has its own motion style and kinds of words, \ie, concrete words and iconic gestures in \grw, abstract ideas and metaphoric gestures in \seamless, and pronouns, intensifiers, and beats in \beat~\cite{mcneill_hand_1996} (Tab.~\ref{tab:windows} in App.~\ref{app:data}). With negatives from all three datasets, the judge could match a clip to its sentence by the dataset alone. We therefore draw all negatives from the clip's own dataset. We also average the sigmoid loss per dataset, so that the largest dataset does not set the shared threshold alone. However, own-dataset negatives do not tie a gesture for ``big'' in \grw to the same word in \beat. We therefore link the datasets through their shared words. For a clip whose word also occurs in another dataset, we score it on eight sentences from that dataset, one with the same marked word and seven with other words. To pick the right sentence, the judge must recognize, \eg, a \grw gesture for ``big'' as a gesture for ``big'' in \beat. $\mathcal{L}_{\text{cross}}$ applies the contrastive and sigmoid losses (Eqs.~\eqref{eq:con} and~\eqref{eq:sig}) to these sentences (Fig.~\ref{fig:judge}).

The judge is trained with the sum of all three losses,
\begin{equation}
\mathcal{L} = \mathcal{L}_{\text{con}} + \mathcal{L}_{\text{sig}} + \mathcal{L}_{\text{cross}},
\label{eq:loss}
\end{equation}
and the final judge averages five training seeds.

\subsection{Scoring}
\label{sec:method:ser}
\label{sec:method:scoring}

Fig.~\ref{fig:method} follows one sample through the steps below. References and floors follow the same steps.

\paragraph{Clip score.} We score how well a clip shows a word with the trained judge. A semantic gesture lasts about 2.5\,s on average and starts about 0.6 to 1\,s before its word~\cite{krauss_why_1998,ter_bekke_hand_2024,donnellan_timing_2022}, which is why samples are 4\,s long. We therefore score each word in a \emph{word span} $\mathcal{T}_w$, from 1\,s before the word starts to 0.5\,s after it ends. A gesture outside this time span does not count towards the score. The clip score is the mean of the five highest frame scores in this span (Fig.~\ref{fig:method}b),
\begin{equation}
S(\mathbf{M}, x, w) = \frac{1}{5} \sum_{t \in \operatorname{top}_5(\mathcal{T}_w)} s(\mathbf{z}_t, \mathbf{e}).
\label{eq:clip}
\end{equation}
References and floors are scored in the span around their own labelled word.

\paragraph{Adjusted score.} Some clips score high on every sentence, \eg, because they move fast or a lot, whatever the word. To account for how high a clip scores in general, we subtract its mean score on 40 fixed sentences $x'_k$ from the same dataset, whose marked words $w'_k$ are unrelated to $w$, \ie, $\mathrm{sim}(w, w'_k) < 0.21$ in a text-embedding space (\eg, not ``big'' for ``large''). The clip then scores high only if it fits its own word better than other words (Fig.~\ref{fig:method}b),
\begin{equation}
\tilde{S}_i^{w}(\mathbf{M}) = S(\mathbf{M}, x_i, w) - \frac{1}{40} \sum_{k=1}^{40} S(\mathbf{M}, x'_k, w'_k).
\label{eq:adj}
\end{equation}

\paragraph{References.}
\label{sec:method:refs}
\label{sec:method:windows}
A word has no single right gesture, as people gesture for the same word in different forms and some show it more clearly than others. We therefore compare a generated clip with human gestures for the same word, instead of with the ground-truth motion alone. For the $i$-th sample and a word $w$, the references $\mathcal{R}_i^{w}$ are the held-out clips of other people who gesture for $w$. We use references only from the sample's own dataset, since typical scores also differ between datasets (App.~\ref{app:negatives}). A clip is a sample only if at least $K = 8$ other people gesture for its word (App.~\ref{app:refcount}), so that no single reference decides its win rate.

Each sample has one marked word. However, a generator receives the whole sentence, so it may gesture for any of its words. We therefore score a clip on its \emph{scored words} $\mathcal{W}_i$, \ie, every word of its sample with at least $K$ references.

\paragraph{Win rate.} Some words have more distinctive gestures than others, so the same score can be high for one word and low for another. We therefore compare the generated clip $\hat{\mathbf{M}}_i$ of the $i$-th sample with each reference $\mathbf{R} \in \mathcal{R}_i^{w}$, on the same sentence $x_i$ and word $w$. Its win rate on $w$ is
\begin{equation}
\mathrm{WR}_i(w) = \frac{1}{|\mathcal{R}_i^{w}|} \sum_{\mathbf{R} \in \mathcal{R}_i^{w}} H\big(\tilde{S}_i^{w}(\hat{\mathbf{M}}_i) - \tilde{S}_i^{w}(\mathbf{R})\big),
\label{eq:win}
\end{equation}
where the step function $H$ is 1 for a positive argument, 0.5 for zero and 0 otherwise (Fig.~\ref{fig:method}c). A clip as semantically expressive as a typical human gesture for the word thus has a win rate of about 0.5. A sample's win rate is the mean over its scored words, $\mathrm{WR}_i = \frac{1}{|\mathcal{W}_i|} \sum_{w \in \mathcal{W}_i} \mathrm{WR}_i(w)$.

\paragraph{Dataset score.} A mean over all samples would weight each word by its number of samples, \eg, ``me'' and ``I'' make up 28\% of the \beat samples. We therefore average within each word first and then over words (Fig.~\ref{fig:method}d). With $\mathcal{V}_d$ the benchmark words of dataset $d$ and $\mathcal{I}_v$ the samples whose marked word is $v \in \mathcal{V}_d$, the dataset score is
\begin{equation}
\overline{\mathrm{WR}}_d = \frac{1}{|\mathcal{V}_d|} \sum_{v \in \mathcal{V}_d} \frac{1}{|\mathcal{I}_v|} \sum_{i \in \mathcal{I}_v} \mathrm{WR}_i.
\label{eq:dataset}
\end{equation}
Each win rate is relative to references from the same dataset, so we can also average win rates across datasets. For a set of datasets $\mathcal{D}$, the combined win rate is
\begin{equation}
\overline{\mathrm{WR}} = \frac{1}{|\mathcal{D}|} \sum_{d \in \mathcal{D}} \overline{\mathrm{WR}}_d.
\label{eq:combined}
\end{equation}

\begin{table*}[t]
\centering
\footnotesize
\setlength{\tabcolsep}{4pt}
\begin{tabular}{@{}lccccccccc@{}}
\toprule
& \multicolumn{3}{c}{\grw} & \multicolumn{3}{c}{\seamless} & \multicolumn{3}{c}{\beat} \\
& \multicolumn{3}{c}{\scriptsize 115 words, 2,275 queries, 606 samples} & \multicolumn{3}{c}{\scriptsize 328 words, 2,328 queries, 1,099 samples} & \multicolumn{3}{c}{\scriptsize 206 words, 1,271 queries, 443 samples} \\
\cmidrule(lr){2-4}\cmidrule(lr){5-7}\cmidrule(lr){8-10}
& Benchmark & \multicolumn{2}{c}{All test words} & Benchmark & \multicolumn{2}{c}{All test words} & Benchmark & \multicolumn{2}{c}{All test words} \\
\cmidrule(lr){3-4}\cmidrule(lr){6-7}\cmidrule(lr){9-10}
Scorer & samples & Matching & Detection & samples & Matching & Detection & samples & Matching & Detection \\
\midrule
FGD features~\cite{yoon_speech_2020} & 0.591 & 0.580 & 0.572 & 0.584 & 0.559 & 0.529 & 0.577 & 0.504 & 0.474 \\
Kinematics & 0.563 & 0.553 & 0.544 & 0.550 & 0.541 & 0.531 & 0.542 & 0.469 & 0.393 \\
CLIP ViT-L/14~\cite{radford_learning_2021}$^\dagger$ & 0.529 & 0.532 & 0.522 & 0.512 & 0.536 & 0.501 & 0.513 & 0.528 & 0.487 \\
X-CLIP~\cite{ni_expanding_2022}$^\dagger$ & 0.511 & 0.514 & 0.517 & 0.505 & 0.510 & 0.493 & 0.493 & 0.512 & 0.524 \\
TMR~\cite{petrovich_tmr_2023}, released & 0.521 & 0.517 & 0.507 & 0.559 & 0.559 & 0.524 & 0.533 & 0.518 & 0.505 \\
\quad retrained from scratch & 0.771 & 0.769 & 0.737 & 0.742 & 0.756 & 0.692 & 0.706 & 0.610 & 0.579 \\
\quad retrained, fine-tuned & 0.766 & 0.759 & 0.724 & 0.750 & 0.762 & 0.672 & 0.679 & 0.605 & 0.576 \\
\midrule
Judge (ours) & \textbf{0.834} & \textbf{0.831} & \textbf{0.817} & \textbf{0.781} & \textbf{0.791} & \textbf{0.714} & \textbf{0.730} & \textbf{0.679} & \textbf{0.604} \\
\bottomrule
\end{tabular}
\caption{\textbf{\Rwa and \gd on held-out human motion} (Sec.~\ref{sec:setup}). Chance is 0.5. A query is the sentence of one held-out clip, on which we score clips of other people. Words and queries count all test words, and benchmark samples gives \rwa on the benchmark samples only (104, 101 and 28 words). $^\dagger$Used as released, on renders of the motion.}
\label{tab:acc}
\end{table*}

\paragraph{SER.} To report scores on a familiar scale, we convert a win rate $\overline{\mathrm{WR}}$ into SER on an Elo-style scale, as used to rank chess players and chatbots~\cite{bradley_rank_1952,elo_rating_1978,chiang_chatbot_2024},
\begin{equation}
\text{SER} = 1500 + 400 \log_{10} \frac{\overline{\mathrm{WR}}}{1 - \overline{\mathrm{WR}}}.
\label{eq:ser}
\end{equation}
A typical human gesture for the word thus scores about 1500, and a clip that beats only 20\% of the references about 1260. We compute 95\% confidence intervals with a bootstrap over words, and rank intervals for the generators.

\section{Experiments}
\label{sec:results}

We organize our experiments along two axes. The first axis is across existing scorers. We test whether our judge recognizes the marked word better than they do, whether its score follows controlled edits, and whether it agrees with people (Sec.~\ref{sec:exp:judge}). The second axis is across generators. We compare ten current generators with human motion and the two floors, out of domain and on \beat (Sec.~\ref{sec:rq3}). Lastly, we ablate the judge and the scoring (Sec.~\ref{sec:ablation}).
\subsection{Setup}
\label{sec:setup}

\paragraph{Existing scorers.} We compare the judge with existing scorers on the same clips (Tab.~\ref{tab:acc}). TMR~\cite{petrovich_tmr_2023} scores a clip by the cosine between its motion and text embeddings. We use the released model, trained on HumanML3D action descriptions~\cite{guo_generating_2022}. TMR is the only existing scorer that embeds 3D motion and text, similar to our judge. We therefore also retrain it on the judge's training clips to separate the effect of our data from that of our design. FGD features~\cite{yoon_speech_2020} and 38 kinematic statistics do not read text, so they score a clip by its distance to the closest held-out gesture for the word. CLIP ViT-L/14~\cite{radford_learning_2021} and X-CLIP~\cite{ni_expanding_2022} score rendered frames against a text that names the marked word. For these scorers, we subtract the mean score on 40 unrelated sentences, as for the judge (Sec.~\ref{sec:method:scoring}). App.~\ref{app:prompts} gives additional details.

\paragraph{Generators.} We evaluate ten generators with their released weights, all trained on \beat, nine of them only on its speaker 2 and MIBURI~\cite{mughal_miburi_2026} on all English speakers. CaMN~\cite{avidan_beat_2022} and DisCo~\cite{liu_disco_2022} are earlier models, used in their audio-only versions. EMAGE~\cite{liu_emage_2024}, MambaTalk~\cite{xu_mambatalk_2024}, SynTalker~\cite{chen_enabling_2024}, GestureLSM~\cite{liu_gesturelsm_2025}, StreamTalk~\cite{zhang_streamtalk_2026} and MIBURI are recent models that learn semantics only implicitly, from the audio or the transcript. SemTalk~\cite{zhang_semtalk_2025} and RAG-Gesture~\cite{mughal_retrieving_2025} target semantic gestures explicitly, through semantic emphasis or by retrieving a gesture for the marked word from a \beat library, when it has that word. Each generator produces one clip per sample from its audio, and the transcript if it accepts text.
\label{sec:method:models}

\paragraph{Floors.} To tell whether a generator shows the word at all, we need the SER of motion that does not show it. We therefore score two kinds of held-out human motion in the same way we score a generated clip. The \emph{other-word floor} uses gestures of other people for a different word, and the \emph{no-gesture floor} uses clips where a person says the same word without a gesture. A generator that shows the word should score above both floors.

\subsection{Evaluating SER as a Metric}
\label{sec:exp:judge}

\paragraph{\Rwa and \gd.} SER is only a robust metric if the judge accurately recognizes which word a gesture shows. We test this with two measures. We take a held-out sentence that marks a word $w$, and score held-out gestures for $w$ and for other words on it. \Rwa is how often a gesture for $w$ scores above a gesture for another word, each compared with 40 gestures for other words. \Gd is how often a gesture for $w$ scores above a clip that says $w$ without a gesture (both averaged over words as in Eq.~\eqref{eq:dataset}, chance 0.5). We report both on all held-out test words, and \rwa also on the benchmark samples.

\paragraph{Judge accuracy.} We test the judge on held-out human motion (Tab.~\ref{tab:acc}). On the benchmark samples, its \rwa is 83.4\% (\grw), 78.1\% (\seamless) and 73.0\% (\beat), and on all held-out test words 83.1\%, 79.1\% and 67.9\%. Its \gd on all test words is 81.7\%, 71.4\% and 60.4\%. \beat is lower for every gesture type (67.6\% to 70.5\%), likely because 83\% of the gestures in a four-hour subset of BEAT have low semantic relevance~\cite{avidan_beat_2022} and its words are mostly pronouns and intensifiers (Tab.~\ref{tab:windows}).

Additionally, we test the judge on unseen words. We remove 35 \grw test words and their close synonyms from training. The judge still picks the right gesture 76.4\% of the time, against 84.4\% when trained on them (App.~\ref{app:unseen}).

\paragraph{Comparison with existing scorers.} We find that existing scorers cannot tell gestures for different words from each other (Tab.~\ref{tab:acc}). The released TMR stays near chance on all three datasets (0.517 to 0.559), as do FGD features, kinematic statistics, CLIP and X-CLIP on \rwa (0.469 to 0.580). Retrained on the same word-labelled gesture clips as our judge, TMR improves from 0.517 to 0.769 on \grw but stays 6 pp below the judge. This is likely because TMR embeds the whole clip as one vector, so the rest of the clip dilutes a short gesture. Our judge instead keeps the five best frames. Prompted vision-language models also stay well below the judge, and App.~\ref{app:vlm} analyzes qualitatively why they fail.

\begin{figure}[t]
\centering
\includegraphics[width=\columnwidth]{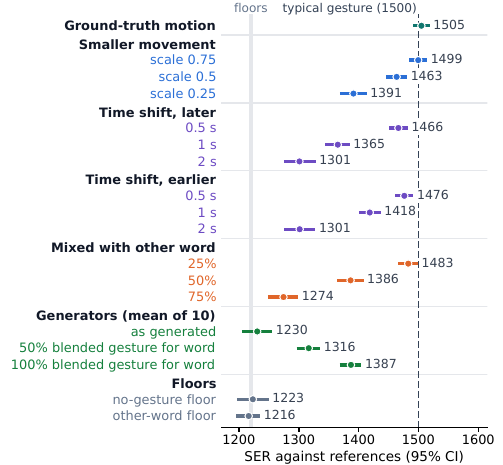}
\caption{\textbf{SER after controlled edits} on the 606 \grw samples (dot: mean, bar: 95\% CI). The ground-truth motion is scaled toward the mean pose, shifted in time against the audio, or mixed with a gesture for another word. Generators: their output as generated, and with a held-out person's gesture for the word blended in at 50\% and 100\%. Shaded: the two floors. Dashed: a typical human gesture (1500).}
\label{fig:degrade}
\end{figure}

\paragraph{Controlled edits.}\label{sec:exp:edits}  We test whether the score follows the meaning of a gesture. First, we degrade real \grw gestures in three ways, each at three strengths. We shrink them toward the clip's mean pose, mix them with a human gesture for an unrelated word, or shift them in time against the audio. We find that every degradation lowers the score gradually toward the floors. Mixing keeps the amount of movement about the same, so the score does not just measure movement. Second, we blend a held-out person's gesture for the word into each generator's output, at 50\% and 100\%. On average over the ten generators, this raises the SER from 1230 to 1316 and 1387 (Fig.~\ref{fig:degrade}). It stays below the ground-truth motion (1505), as the pasted gesture shows the word but does not fit the generator's surrounding motion. In contrast, blending in a gesture for an unrelated word adds the same amount of human motion but lowers the score. Every generator shows this pattern. Overall, SER reliably tracks the semantic expressiveness of a gesture, \ie, what it shows and when, for human and generated gestures.

\paragraph{Human agreement.}\label{sec:exp:people} Three raters compared 150 pairs of clips from benchmark samples and chose the clip that shows the marked word better (App.~\ref{app:human}). The judge agrees with the majority of two raters on 79\% of the pairs of a generated clip and a reference ($\kappa = 0.57$), close to the inter-annotator agreement of 83\% ($\kappa = 0.66$). Raters also often see no gesture for the word in generated motion. When both clips of a pair are generated, they answer that neither motion shows the gesture for the word in 55\% of cases, against only 7\% when both clips are references.

\begin{figure}[t]
\centering
\begin{overpic}[width=\columnwidth]{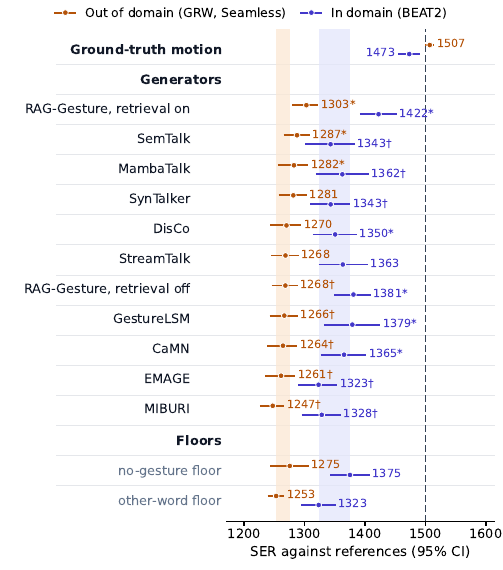}
\input{figs/rank_pair_cites}
\end{overpic}
\caption{\textbf{Benchmark ranking of ten generators} against the ground-truth motion and two floors. SER out of domain (amber; \grw, \seamless) and in domain (indigo; \beat), with 95\% CIs. Rows sorted by out-of-domain SER. Shaded: floors. Dashed: a typical human gesture. Significantly $^*$above the other-word floor or $^\dagger$below the top generator.}
\label{fig:rank}
\end{figure}

\subsection{Benchmarking Current Generators}
\label{sec:rq3}

With SER established as a metric, we now use it to benchmark ten current generators. Fig.~\ref{fig:rank} shows the SER of each generator, the ground-truth motion, and both floors. Out-of-domain means \grw and \seamless, and in-domain means \beat, the generators' training data. Stars ($^*$) mark generators significantly above the other-word floor, and daggers ($^\dagger$) significantly below the top generator. Two generators typically differ significantly when their gap exceeds about 32 SER (App.~\ref{app:pairs}).

\paragraph{Gap to human motion.} Semantically expressive gestures remain challenging for all ten generators. The ground-truth motion scores 1507 out of domain, and the generators score 1247 to 1303, which leaves a gap of about 200 to 260 points to human motion. All generators score in a narrow band close to the floors, within 56 SER of each other. Their order stays the same over three inference seeds (Spearman $\rho \geq 0.98$). Overall, all generators show the meaning of words less clearly than people do, which leaves clear room for improvement in semantic expressiveness.

\paragraph{Bias toward human motion.} The gap could also come from a preference of the judge for human motion. To check this, we first pass real gestures through the encoder and decoder of six generators, so that they take on each generator's motion format. They still score 111 to 265 SER above the generator's own output. Second, we change real gestures to match the hand speed, movement size, and posture of EMAGE's motion. The changed gestures still beat gestures for another word changed in the same way ($+0.23$ win rate), and score higher than EMAGE's output (App.~\ref{app:format}). Third, adding human motion alone does not raise the SER. Blending a human gesture for an unrelated word into generated motion lowers it from 1230 to 1195, while a gesture for the marked word raises it to 1387. Lastly, people rate generated clips as low as the judge does (win rate against the references of 0.24 for people and 0.23 for the judge). The gap thus reflects what the generated gestures show, not a preference of the judge for human motion.

\paragraph{Semantic generators and the floors.} Generators that target semantic gestures rank highest, but they still score close to the floors. RAG-Gesture with retrieval scores highest, 35 SER above the same model without retrieval, as it retrieves a gesture for the marked word when its \beat library has that word. Only RAG-Gesture with retrieval ($+0.049$ win rate), SemTalk ($+0.033$), and MambaTalk ($+0.028$) score significantly above the other-word floor ($^*$ in Fig.~\ref{fig:rank}). SemTalk ranks second, but its gain does not come from gestures for the word, which fits its own claim of emphasis at selected frames. The no-gesture floor sits slightly above the other-word floor, as a wrong gesture is worse than none.

\paragraph{The gap remains on \beat.} The gap above is measured out of domain, on speech the generators never saw. To test whether this unfamiliar speech causes it, we also score them on \beat, their training data. Here the ground-truth motion scores 1473, and the generators score 1323 to 1422, still 51 to 150 points lower. RAG-Gesture with retrieval is again first, as its \beat library covers 96\% of the samples, while DisCo, EMAGE, SemTalk and MIBURI score below the no-gesture floor after correction. The order of the generators differs between the three datasets (Spearman $\rho$ of 0.24 to 0.47), likely because each dataset tests different kinds of words. However, all generators score below human motion on every dataset. Lastly, many benchmark words never occur in the generators' training speech. Generators score slightly higher on words they have heard, while human motion scores the same on both groups. However, these unfamiliar words explain only a small part of the gap (App.~\ref{app:unfamiliar}).

\begin{table}[t]
\centering
\footnotesize
\setlength{\tabcolsep}{2.2pt}
\begin{tabular}{@{}lcccccc@{}}
\toprule
& \multicolumn{2}{c}{GRW} & Seamless & BEAT2 & Yes/no & Gap \\
\cmidrule(lr){2-3}
Judge & Match. & Detect. & Match. & Match. & acc. & (SER) \\
\midrule
Both losses (ours) & 0.829 & 0.814 & 0.789 & 0.677 & 0.707 & 192 \\
w/o $\mathcal{L}_{\text{sig}}$ & 0.829 & 0.817 & 0.793 & 0.685 & 0.695 & 204 \\
w/o $\mathcal{L}_{\text{con}}$ & 0.816 & 0.797 & 0.768 & 0.659 & 0.690 & 167 \\
w/o $\mathcal{L}_{\text{cross}}$ & 0.811 & 0.795 & 0.788 & 0.674 & 0.703 & 209 \\
\quad and all-dataset neg. & 0.811 & 0.800 & 0.787 & 0.684 & 0.692 & 203 \\
\bottomrule
\end{tabular}
\caption{\textbf{Ablation of the judge} (3 seeds averaged, clips of Tab.~\ref{tab:acc}). Match.: \rwa. Detect.: \gd. Yes/no: balanced accuracy with one threshold for all sentences. Gap: ground-truth SER minus best generator, out of domain. Last row: negatives from all datasets.}
\label{tab:ablation}
\end{table}

\subsection{Ablation Study}
\label{sec:ablation}

Tab.~\ref{tab:ablation} changes one part of the judge at a time. For every variant, the ground-truth motion stays 167 to 209 SER above the best generator, and no generator scores above the no-gesture floor. Our conclusions thus do not depend on these choices. Without $\mathcal{L}_{\text{sig}}$, the judge ranks gestures as well as with both losses, and without $\mathcal{L}_{\text{con}}$ it is worse. The sigmoid loss mainly puts the scores of all sentences on one scale, so that one threshold decides whether a clip shows its word. SER does not need this, as it compares clips on the same sentence, but it lets the judge be used on its own. Without $\mathcal{L}_{\text{cross}}$, \rwa on \grw drops from 0.829 to 0.811. Negatives from all datasets give about the same accuracy. However, own-dataset negatives are important, as otherwise the judge partly matches clips to sentences by dataset (App.~\ref{app:negatives}).
\section{Conclusion}
\label{sec:conclusion}

Current benchmarks for co-speech gesture generation measure rhythm and realism, not whether a gesture shows the meaning of the speech. We introduce a benchmark that measures this semantic expressiveness. A judge trained on word-level gesture labels from three datasets scores how well a clip shows a marked word, and SER compares a generated clip with human gestures for the same word on an Elo-style scale, so a new generator needs no user study. The judge picks the gesture for the marked word in up to 83.1\% of comparisons, where existing scorers stay near chance, and SER falls gradually when a real gesture is shrunk, mixed with another gesture or shifted in time.

Semantically expressive gestures remain challenging for all ten generators we test, with a gap of 200 to 260 SER to human motion out of domain and a smaller one on \beat, their training data. Current generators already follow the rhythm of speech well. We hope that SER helps future generators close this gap.

\section*{LLM Usage Statement}
Large language models, including ChatGPT and Claude, were used to improve the language of the paper and to help edit code. The authors reviewed all content produced with their help and take full responsibility for the final paper.

{
    \small
    \bibliographystyle{ieeenat_fullname}
    \bibliography{main}

@incollection{avidan_beat_2022,
	address = {Cham},
	series = {Lecture {Notes} in {Computer} {Science}},
	title = {{BEAT}: {A} {Large}-{Scale} {Semantic} and {Emotional} {Multi}-modal {Dataset} for {Conversational} {Gestures} {Synthesis}},
	volume = {13667},
	isbn = {978-3-031-20070-0 978-3-031-20071-7},
	shorttitle = {{BEAT}},
	url = {https://link.springer.com/10.1007/978-3-031-20071-7_36},
	doi = {10.1007/978-3-031-20071-7_36},
	language = {en},
	urldate = {2026-10-26},
	booktitle = {Computer {Vision} – {ECCV} 2022},
	publisher = {Springer Nature Switzerland},
	author = {Liu, Haiyang and others},
	editor = {Avidan, Shai and Brostow, Gabriel and Cissé, Moustapha and Farinella, Giovanni Maria and Hassner, Tal},
	year = {2022},
	doi = {10.1007/978-3-031-20071-7_36},
}

@inproceedings{liu_disco_2022,
	address = {New York, NY, USA},
	series = {{MM} '22},
	title = {{DisCo}: {Disentangled} {Implicit} {Content} and {Rhythm} {Learning} for {Diverse} {Co}-{Speech} {Gestures} {Synthesis}},
	isbn = {978-1-4503-9203-7},
	shorttitle = {{DisCo}},
	url = {https://dl.acm.org/doi/10.1145/3503161.3548400},
	doi = {10.1145/3503161.3548400},
	urldate = {2026-10-26},
	booktitle = {Proceedings of the 30th {ACM} {International} {Conference} on {Multimedia}},
	publisher = {Association for Computing Machinery},
	author = {Liu, Haiyang and others},
	month = oct,
	year = {2022},
}

@inproceedings{liu_emage_2024,
	booktitle = {2024 {IEEE}/{CVF} Conference on {Computer} {Vision} and {Pattern} {Recognition} ({CVPR})},
	title = {{EMAGE}: {Towards} {Unified} {Holistic} {Co}-{Speech} {Gesture} {Generation} via {Expressive} {Masked} {Audio} {Gesture} {Modeling}},
	shorttitle = {{EMAGE}},
	url = {https://openaccess.thecvf.com/content/CVPR2024/html/Liu_EMAGE_Towards_Unified_Holistic_Co-Speech_Gesture_Generation_via_Expressive_Masked_CVPR_2024_paper.html},
	language = {en},
	urldate = {2026-10-26},
	author = {Liu, Haiyang and others},
	year = {2024},
}

@inproceedings{zhang_semtalk_2025,
	booktitle = {2025 {IEEE}/{CVF} International {Conference} on {Computer} {Vision} ({ICCV})},
	title = {{SemTalk}: {Holistic} {Co}-speech {Motion} {Generation} with {Frame}-level {Semantic} {Emphasis}},
	shorttitle = {{SemTalk}},
	url = {https://openaccess.thecvf.com/content/ICCV2025/html/Zhang_SemTalk_Holistic_Co-speech_Motion_Generation_with_Frame-level_Semantic_Emphasis_ICCV_2025_paper.html},
	language = {en},
	urldate = {2026-10-26},
	author = {Zhang, Xiangyue and others},
	year = {2025},
}

@inproceedings{liu_gesturelsm_2025,
	title = {{GestureLSM}: {Latent} {Shortcut} {Based} {Co}-{Speech} {Gesture} {Generation} with {Spatial}-{Temporal} {Modeling}},
	issn = {2380-7504},
	shorttitle = {{GestureLSM}},
	url = {https://ieeexplore.ieee.org/document/11445869},
	doi = {10.1109/ICCV51701.2025.01017},
	urldate = {2026-10-26},
	booktitle = {2025 {IEEE}/{CVF} {International} {Conference} on {Computer} {Vision} ({ICCV})},
	author = {Liu, Pinxin and Song, Luchuan and Huang, Junhua and Liu, Haiyang and Xu, Chenliang},
	month = oct,
	year = {2025},
	note = {ISSN: 2380-7504},
}

@inproceedings{xu_mambatalk_2024,
	title = {{MambaTalk}: {Efficient} {Holistic} {Gesture} {Synthesis} with {Selective} {State} {Space} {Models}},
	volume = {37},
	shorttitle = {{MambaTalk}},
	url = {https://proceedings.neurips.cc/paper_files/paper/2024/hash/23c9c94227f937cfb50592a15e7fbb63-Abstract-Conference.html},
	doi = {10.52202/079017-0633},
	urldate = {2026-10-26},
	booktitle = {Advances in {Neural} {Information} {Processing} {Systems}},
	publisher = {Curran Associates, Inc.},
	author = {Xu, Zunnan and others},
	year = {2024},
}

@inproceedings{chen_enabling_2024,
	address = {New York, NY, USA},
	series = {{MM} '24},
	title = {Enabling {Synergistic} {Full}-{Body} {Control} in {Prompt}-{Based} {Co}-{Speech} {Motion} {Generation}},
	isbn = {979-8-4007-0686-8},
	url = {https://dl.acm.org/doi/10.1145/3664647.3680847},
	doi = {10.1145/3664647.3680847},
	urldate = {2026-10-26},
	booktitle = {Proceedings of the 32nd {ACM} {International} {Conference} on {Multimedia}},
	publisher = {Association for Computing Machinery},
	author = {Chen, Bohong and Li, Yumeng and Ding, Yao-Xiang and Shao, Tianjia and Zhou, Kun},
	month = oct,
	year = {2024},
}

@inproceedings{mughal_retrieving_2025,
	booktitle = {2025 {IEEE}/{CVF} Conference on {Computer} {Vision} and {Pattern} {Recognition} ({CVPR})},
	title = {Retrieving {Semantics} from the {Deep}: an {RAG} {Solution} for {Gesture} {Synthesis}},
	shorttitle = {Retrieving {Semantics} from the {Deep}},
	url = {https://openaccess.thecvf.com/content/CVPR2025/html/Mughal_Retrieving_Semantics_from_the_Deep_an_RAG_Solution_for_Gesture_CVPR_2025_paper.html},
	language = {en},
	urldate = {2026-10-26},
	author = {Mughal, M. Hamza and Dabral, Rishabh and Scholman, Merel C. J. and Demberg, Vera and Theobalt, Christian},
	year = {2025},
}

@inproceedings{mughal_miburi_2026,
	booktitle = {2026 {IEEE}/{CVF} Conference on {Computer} {Vision} and {Pattern} {Recognition} ({CVPR})},
	title = {{MIBURI}: {Towards} {Expressive} {Interactive} {Gesture} {Synthesis}},
	shorttitle = {{MIBURI}},
	url = {https://openaccess.thecvf.com/content/CVPR2026/html/Mughal_MIBURI_Towards_Expressive_Interactive_Gesture_Synthesis_CVPR_2026_paper.html},
	language = {en},
	urldate = {2026-10-26},
	author = {Mughal, M. Hamza and Dabral, Rishabh and Demberg, Vera and Theobalt, Christian},
	year = {2026},
}

@inproceedings{zhang_streamtalk_2026,
	title = {{StreamTalk}: {Streaming} {Co}-{Speech} {Gesture} {Generation} with {Key}-{Pose} {Anchoring}},
	shorttitle = {{StreamTalk}},
	url = {http://arxiv.org/abs/2608.01643},
	doi = {10.48550/arXiv.2608.01643},
	urldate = {2026-10-26},
	author = {Zhang, Xiangyue and Li, Jianfang and Zhang, Jiaxu and Yang, Kaixing and Hoi, Steven},
	month = aug,
	year = {2026},
	booktitle = {Computer {Vision} – {ECCV} 2026},
}

@article{zhang_semantic_2024,
	title = {Semantic {Gesticulator}: {Semantics}-{Aware} {Co}-{Speech} {Gesture} {Synthesis}},
	volume = {43},
	issn = {0730-0301},
	shorttitle = {Semantic {Gesticulator}},
	url = {https://dl.acm.org/doi/10.1145/3658134},
	doi = {10.1145/3658134},
	number = {4},
	urldate = {2026-10-26},
	journal = {ACM Transactions on Graphics (TOG)},
	author = {Zhang, Zeyi and others},
	month = jul,
	year = {2024},
	pages = {136:1--136:17},
}

@article{yoon_speech_2020,
	title = {Speech gesture generation from the trimodal context of text, audio, and speaker identity},
	volume = {39},
	issn = {0730-0301},
	url = {https://dl.acm.org/doi/10.1145/3414685.3417838},
	doi = {10.1145/3414685.3417838},
	number = {6},
	urldate = {2026-10-26},
	journal = {ACM Transactions on Graphics (TOG)},
	author = {Yoon, Youngwoo and others},
	month = nov,
	year = {2020},
	pages = {222:1--222:16},
}

@article{kucherenko__evaluating_2024,
	title = {Evaluating {Gesture} {Generation} in a {Large}-scale {Open} {Challenge}: {The} {GENEA} {Challenge} 2022},
	volume = {43},
	issn = {0730-0301},
	shorttitle = {Evaluating {Gesture} {Generation} in a {Large}-scale {Open} {Challenge}},
	url = {https://dl.acm.org/doi/10.1145/3656374},
	doi = {10.1145/3656374},
	number = {3},
	urldate = {2026-10-26},
	journal = {ACM Transactions on Graphics},
	author = {Kucherenko, Taras and others},
	month = jun,
	year = {2024},
	pages = {32:1--32:28},
}

@misc{nagy_towards_2024,
	title = {Towards a {GENEA} {Leaderboard} -- an {Extended}, {Living} {Benchmark} for {Evaluating} and {Advancing} {Conversational} {Motion} {Synthesis}},
	url = {http://arxiv.org/abs/2410.06327},
	doi = {10.48550/arXiv.2410.06327},
	urldate = {2026-10-26},
	publisher = {arXiv},
	author = {Nagy, Rajmund and others},
	month = oct,
	year = {2024},
	note = {arXiv:2410.06327 [cs.HC]},
}

@misc{nagy_genea_2026,
	title = {The {GENEA} {Challenge} 2026: {A} {Large}-{Scale} {Disentangled} {Evaluation} of {Speech}-{Driven} {Gesture} {Generation} on the {Seamless} {Interaction} {Dataset}},
	shorttitle = {The {GENEA} {Challenge} 2026},
	url = {http://arxiv.org/abs/2608.10839},
	doi = {10.48550/arXiv.2608.10839},
	urldate = {2026-10-26},
	publisher = {arXiv},
	author = {Nagy, Rajmund and others},
	month = aug,
	year = {2026},
	note = {arXiv:2608.10839 [cs.CV]},
}

@article{nyatsanga_comprehensive_2023,
	title = {A {Comprehensive} {Review} of {Data}-{Driven} {Co}-{Speech} {Gesture} {Generation}},
	volume = {42},
	copyright = {© 2023 Eurographics - The European Association for Computer Graphics and John Wiley \& Sons Ltd.},
	issn = {1467-8659},
	url = {https://onlinelibrary.wiley.com/doi/abs/10.1111/cgf.14776},
	doi = {10.1111/cgf.14776},
	language = {en},
	number = {2},
	urldate = {2026-10-26},
	journal = {Computer Graphics Forum},
	author = {Nyatsanga, S. and Kucherenko, T. and Ahuja, C. and Henter, G. E. and Neff, M.},
	year = {2023},
	pages = {569--596},
}

@inproceedings{petrovich_tmr_2023,
	booktitle = {2023 {IEEE}/{CVF} International {Conference} on {Computer} {Vision} ({ICCV})},
	title = {{TMR}: {Text}-to-{Motion} {Retrieval} {Using} {Contrastive} {3D} {Human} {Motion} {Synthesis}},
	shorttitle = {{TMR}},
	url = {https://openaccess.thecvf.com/content/ICCV2023/html/Petrovich_TMR_Text-to-Motion_Retrieval_Using_Contrastive_3D_Human_Motion_Synthesis_ICCV_2023_paper.html},
	language = {en},
	urldate = {2026-10-26},
	author = {Petrovich, Mathis and Black, Michael J. and Varol, Gül},
	year = {2023},
}

@inproceedings{guo_generating_2022,
	booktitle = {2022 {IEEE}/{CVF} Conference on {Computer} {Vision} and {Pattern} {Recognition} ({CVPR})},
	title = {Generating {Diverse} and {Natural} {3D} {Human} {Motions} {From} {Text}},
	url = {https://openaccess.thecvf.com/content/CVPR2022/html/Guo_Generating_Diverse_and_Natural_3D_Human_Motions_From_Text_CVPR_2022_paper.html},
	language = {en},
	urldate = {2026-10-26},
	author = {Guo, Chuan and others},
	year = {2022},
}

@inproceedings{hessel_clipscore_2021,
	address = {Online and Punta Cana, Dominican Republic},
	title = {{CLIPScore}: {A} {Reference}-free {Evaluation} {Metric} for {Image} {Captioning}},
	shorttitle = {{CLIPScore}},
	url = {https://aclanthology.org/2021.emnlp-main.595/},
	doi = {10.18653/v1/2021.emnlp-main.595},
	urldate = {2026-10-26},
	booktitle = {Proceedings of the 2021 {Conference} on {Empirical} {Methods} in {Natural} {Language} {Processing}},
	publisher = {Association for Computational Linguistics},
	author = {Hessel, Jack and Holtzman, Ari and Forbes, Maxwell and Le Bras, Ronan and Choi, Yejin},
	editor = {Moens, Marie-Francine and Huang, Xuanjing and Specia, Lucia and Yih, Scott Wen-tau},
	month = nov,
	year = {2021},
}

@inproceedings{chiang_chatbot_2024,
	title = {Chatbot {Arena}: {An} {Open} {Platform} for {Evaluating} {LLMs} by {Human} {Preference}},
	issn = {2640-3498},
	shorttitle = {Chatbot {Arena}},
	url = {https://proceedings.mlr.press/v235/chiang24b.html},
	language = {en},
	urldate = {2026-10-26},
	booktitle = {Proceedings of the 41st {International} {Conference} on {Machine} {Learning}},
	publisher = {PMLR},
	author = {Chiang, Wei-Lin and others},
	month = jul,
	year = {2024},
}

@inproceedings{hegde_recognizing_2026,
	title = {Recognizing {Co}-{Speech} {Gestures} in-the-{Wild}},
	url = {http://arxiv.org/abs/2605.31589},
	doi = {10.48550/arXiv.2605.31589},
	urldate = {2026-10-26},
	author = {Hegde, Sindhu B. and Prajwal, K. R. and Zisserman, Andrew},
	month = aug,
	year = {2026},
	booktitle = {Computer {Vision} – {ECCV} 2026},
}

@inproceedings{pavlakos_expressive_2019,
	address = {Long Beach, CA, USA},
	title = {Expressive {Body} {Capture}: {3D} {Hands}, {Face}, and {Body} {From} a {Single} {Image}},
	copyright = {https://doi.org/10.15223/policy-029},
	isbn = {978-1-7281-3293-8},
	shorttitle = {Expressive {Body} {Capture}},
	url = {https://ieeexplore.ieee.org/document/8953319/},
	doi = {10.1109/CVPR.2019.01123},
	language = {en},
	urldate = {2026-10-26},
	booktitle = {2019 {IEEE}/{CVF} {Conference} on {Computer} {Vision} and {Pattern} {Recognition} ({CVPR})},
	publisher = {IEEE},
	author = {Pavlakos, Georgios and others},
	month = jun,
	year = {2019},
}

@inproceedings{baradel_multi-hmr_2024,
	address = {Berlin, Heidelberg},
	title = {Multi-{HMR}: {Multi}-person {Whole}-{Body} {Human} {Mesh} {Recovery} in a {Single} {Shot}},
	isbn = {978-3-031-73336-9},
	shorttitle = {Multi-{HMR}},
	url = {https://doi.org/10.1007/978-3-031-73337-6_12},
	doi = {10.1007/978-3-031-73337-6_12},
	urldate = {2026-10-26},
	booktitle = {Computer {Vision} – {ECCV} 2024: 18th {European} {Conference}, {Milan}, {Italy}, {September} 29–{October} 4, 2024, {Proceedings}, {Part} {XXIII}},
	publisher = {Springer-Verlag},
	author = {Baradel, Fabien and others},
	month = oct,
	year = {2024},
}

@inproceedings{pavlakos_reconstructing_2024,
	booktitle = {2024 {IEEE}/{CVF} Conference on {Computer} {Vision} and {Pattern} {Recognition} ({CVPR})},
	title = {Reconstructing {Hands} in {3D} with {Transformers}},
	url = {https://openaccess.thecvf.com/content/CVPR2024/html/Pavlakos_Reconstructing_Hands_in_3D_with_Transformers_CVPR_2024_paper.html},
	language = {en},
	urldate = {2026-10-26},
	author = {Pavlakos, Georgios and Shan, Dandan and Radosavovic, Ilija and Kanazawa, Angjoo and Fouhey, David and Malik, Jitendra},
	year = {2024},
}

@article{raffel_exploring_2020,
	title = {Exploring the {Limits} of {Transfer} {Learning} with a {Unified} {Text}-to-{Text} {Transformer}},
	volume = {21},
	issn = {1533-7928},
	url = {http://jmlr.org/papers/v21/20-074.html},
	number = {140},
	urldate = {2026-10-26},
	journal = {Journal of Machine Learning Research},
	author = {Raffel, Colin and others},
	year = {2020},
	pages = {1--67},
}

@misc{oord_representation_2019,
	title = {Representation {Learning} with {Contrastive} {Predictive} {Coding}},
	url = {http://arxiv.org/abs/1807.03748},
	doi = {10.48550/arXiv.1807.03748},
	urldate = {2026-10-26},
	publisher = {arXiv},
	author = {Oord, Aaron van den and Li, Yazhe and Vinyals, Oriol},
	month = jan,
	year = {2019},
	note = {arXiv:1807.03748 [cs.LG]},
}

@inproceedings{radford_learning_2021,
	title = {Learning {Transferable} {Visual} {Models} {From} {Natural} {Language} {Supervision}},
	issn = {2640-3498},
	url = {https://proceedings.mlr.press/v139/radford21a.html},
	language = {en},
	urldate = {2026-10-26},
	booktitle = {Proceedings of the 38th {International} {Conference} on {Machine} {Learning}},
	publisher = {PMLR},
	author = {Radford, Alec and others},
	month = jul,
	year = {2021},
}

@inproceedings{zhai_sigmoid_2023,
	title = {Sigmoid {Loss} for {Language} {Image} {Pre}-{Training}},
	issn = {2380-7504},
	url = {https://ieeexplore.ieee.org/document/10377550},
	doi = {10.1109/ICCV51070.2023.01100},
	urldate = {2026-10-26},
	booktitle = {2023 {IEEE}/{CVF} {International} {Conference} on {Computer} {Vision} ({ICCV})},
	author = {Zhai, Xiaohua and Mustafa, Basil and Kolesnikov, Alexander and Beyer, Lucas},
	month = oct,
	year = {2023},
	note = {ISSN: 2380-7504},
}

@misc{wang_qwen2-vl_2024,
	title = {Qwen2-{VL}: {Enhancing} {Vision}-{Language} {Model}'s {Perception} of the {World} at {Any} {Resolution}},
	shorttitle = {Qwen2-{VL}},
	url = {http://arxiv.org/abs/2409.12191},
	doi = {10.48550/arXiv.2409.12191},
	urldate = {2026-10-26},
	publisher = {arXiv},
	author = {Wang, Peng and others},
	month = oct,
	year = {2024},
	note = {arXiv:2409.12191 [cs.CV]},
}

@article{dargue_when_2019,
	address = {US},
	title = {When our hands help us understand: {A} meta-analysis into the effects of gesture on comprehension},
	volume = {145},
	issn = {1939-1455},
	shorttitle = {When our hands help us understand},
	doi = {10.1037/bul0000202},
	number = {8},
	journal = {Psychological Bulletin},
	publisher = {American Psychological Association},
	author = {Dargue, Nicole and Sweller, Naomi and Jones, Michael P.},
	year = {2019},
	pages = {765--784},
}

@article{bradley_rank_1952,
	title = {Rank {Analysis} of {Incomplete} {Block} {Designs}: {I}. {The} {Method} of {Paired} {Comparisons}},
	volume = {39},
	issn = {0006-3444},
	shorttitle = {Rank {Analysis} of {Incomplete} {Block} {Designs}},
	url = {https://www.jstor.org/stable/2334029},
	doi = {10.2307/2334029},
	number = {3/4},
	urldate = {2026-10-26},
	journal = {Biometrika},
	publisher = {[Oxford University Press, Biometrika Trust]},
	author = {Bradley, Ralph Allan and Terry, Milton E.},
	year = {1952},
	pages = {324--345},
}

@book{kendon_gesture_2004,
	address = {Cambridge},
	title = {Gesture: {Visible} {Action} as {Utterance}},
	isbn = {978-0-521-83525-1},
	shorttitle = {Gesture},
	url = {https://www.cambridge.org/core/books/gesture/8D13E32E474A10800DAAC09DE6CF320D},
	doi = {10.1017/CBO9780511807572},
	urldate = {2026-10-26},
	publisher = {Cambridge University Press},
	author = {Kendon, Adam},
	year = {2004},
}

@book{mcneill_hand_1996,
	address = {Chicago, IL},
	title = {Hand and {Mind}: {What} {Gestures} {Reveal} about {Thought}},
	isbn = {978-0-226-56134-9},
	shorttitle = {Hand and {Mind}},
	url = {https://press.uchicago.edu/ucp/books/book/chicago/H/bo3641188.html},
	language = {en},
	urldate = {2026-10-26},
	publisher = {University of Chicago Press},
	author = {McNeill, David},
	month = jan,
	year = {1996},
}

@book{elo_rating_1978,
	address = {New York},
	title = {The rating of chessplayers, past and present},
	isbn = {978-0-668-04721-0},
	language = {en},
	publisher = {Arco Pub},
	author = {Elo, Arpad E.},
	year = {1978},
}

@misc{agrawal_seamless_2025,
	title = {Seamless {Interaction}: {Dyadic} {Audiovisual} {Motion} {Modeling} and {Large}-{Scale} {Dataset}},
	shorttitle = {Seamless {Interaction}},
	url = {http://arxiv.org/abs/2506.22554},
	doi = {10.48550/arXiv.2506.22554},
	urldate = {2026-10-26},
	publisher = {arXiv},
	author = {Agrawal, Vasu and others},
	month = jul,
	year = {2025},
	note = {arXiv:2506.22554 [cs.CV]},
}

@article{donnellan_timing_2022,
	title = {Timing relationships between representational gestures and speech: {A} corpus based investigation},
	volume = {44},
	shorttitle = {Timing relationships between representational gestures and speech},
	url = {https://escholarship.org/uc/item/7w349725},
	language = {en},
	number = {44},
	urldate = {2026-10-27},
	journal = {Proceedings of the Annual Meeting of the Cognitive Science Society},
	author = {Donnellan, Ed and Özder, Levent Emir and Man, Hillarie and Grzyb, Beata and Gu, Yan and Vigliocco, Gabriella},
	year = {2022},
}

@article{ter_bekke_hand_2024,
	title = {Hand {Gestures} {Have} {Predictive} {Potential} {During} {Conversation}: {An} {Investigation} of the {Timing} of {Gestures} in {Relation} to {Speech}},
	volume = {48},
	issn = {1551-6709},
	shorttitle = {Hand {Gestures} {Have} {Predictive} {Potential} {During} {Conversation}},
	url = {https://onlinelibrary.wiley.com/doi/abs/10.1111/cogs.13407},
	doi = {10.1111/cogs.13407},
	language = {en},
	number = {1},
	urldate = {2026-10-27},
	journal = {Cognitive Science},
	author = {ter Bekke, Marlijn and Drijvers, Linda and Holler, Judith},
	year = {2024},
	pages = {e13407},
}

@article{krauss_why_1998,
	title = {Why {Do} {We} {Gesture} {When} {We} {Speak}?},
	volume = {7},
	issn = {0963-7214},
	url = {https://doi.org/10.1111/1467-8721.ep13175642},
	doi = {10.1111/1467-8721.ep13175642},
	language = {EN},
	number = {2},
	urldate = {2026-10-27},
	journal = {Current Directions in Psychological Science},
	publisher = {SAGE Publications Inc},
	author = {Krauss, Robert M.},
	month = apr,
	year = {1998},
	pages = {54--54},
}

@inproceedings{ni_expanding_2022,
	title = {Expanding {Language}-{Image} {Pretrained} {Models} for {General} {Video} {Recognition}},
	booktitle = {Computer {Vision} -- {ECCV} 2022},
	author = {Ni, Bolin and others},
	year = {2022},
	note = {arXiv:2208.02816 [cs.CV]},
}

@inproceedings{radford_robust_2023,
	title = {Robust {Speech} {Recognition} via {Large}-{Scale} {Weak} {Supervision}},
	booktitle = {Proceedings of the 40th {International} {Conference} on {Machine} {Learning}},
	author = {Radford, Alec and Kim, Jong Wook and Xu, Tao and Brockman, Greg and McLeavey, Christine and Sutskever, Ilya},
	year = {2023},
}

@inproceedings{lea_temporal_2017,
	title = {Temporal {Convolutional} {Networks} for {Action} {Segmentation} and {Detection}},
	booktitle = {Proceedings of the {IEEE} {Conference} on {Computer} {Vision} and {Pattern} {Recognition} ({CVPR})},
	author = {Lea, Colin and Flynn, Michael D. and Vidal, Ren{\'e} and Reiter, Austin and Hager, Gregory D.},
	year = {2017},
	doi = {10.1109/CVPR.2017.113},
}

@inproceedings{goel_humans_2023,
	title = {Humans in {4D}: Reconstructing and Tracking Humans with Transformers},
	booktitle = {Proceedings of the {IEEE/CVF} International Conference on Computer Vision ({ICCV})},
	author = {Goel, Shubham and Pavlakos, Georgios and Rajasegaran, Jathushan and Kanazawa, Angjoo and Malik, Jitendra},
	year = {2023},
	note = {arXiv:2305.20091 [cs.CV]},
}

@article{ao_gesturediffuclip_2023,
	title = {{GestureDiffuCLIP}: {Gesture} {Diffusion} {Model} with {CLIP} {Latents}},
	author = {Ao, Tenglong and Zhang, Zeyi and Liu, Libin},
	journal = {ACM Transactions on Graphics},
	volume = {42},
	number = {4},
	year = {2023},
	doi = {10.1145/3592097},
}

@misc{milkin_perceptually_2026,
	title = {Perceptually {Grounded} and {Semantics}-{Aware} {Evaluation} for {Holistic} {Co}-{Speech} {Gesture} {Generation}},
	url = {http://arxiv.org/abs/2610.11669},
	author = {Milkin, Nick and Liu, Lanmiao and Ghaleb, Esam and Özyürek, Aslı and Yumak, Zerrin},
	month = oct,
	year = {2026},
	note = {arXiv:2610.11669 [cs.CV]},
}

@inproceedings{kucherenko_gesticulator_2020,
	address = {New York, NY, USA},
	series = {{ICMI} '20},
	title = {Gesticulator: {A} {Framework} for {Semantically}-{Aware} {Speech}-{Driven} {Gesture} {Generation}},
	url = {https://doi.org/10.1145/3382507.3418815},
	doi = {10.1145/3382507.3418815},
	booktitle = {Proceedings of the 2020 {International} {Conference} on {Multimodal} {Interaction}},
	publisher = {Association for Computing Machinery},
	author = {Kucherenko, Taras and others},
	year = {2020},
}

@inproceedings{liang_seeg_2022,
	title = {{SEEG}: {Semantic} {Energized} {Co}-{Speech} {Gesture} {Generation}},
	url = {https://openaccess.thecvf.com/content/CVPR2022/html/Liang_SEEG_Semantic_Energized_Co-Speech_Gesture_Generation_CVPR_2022_paper.html},
	doi = {10.1109/CVPR52688.2022.01022},
	booktitle = {2022 {IEEE}/{CVF} {Conference} on {Computer} {Vision} and {Pattern} {Recognition} ({CVPR})},
	author = {Liang, Yuanzhi and Feng, Qianyu and Zhu, Linchao and Hu, Li and Pan, Pan and Yang, Yi},
	year = {2022},
}

@inproceedings{zhi_livelyspeaker_2023,
	title = {{LivelySpeaker}: {Towards} {Semantic}-{Aware} {Co}-{Speech} {Gesture} {Generation}},
	url = {https://openaccess.thecvf.com/content/ICCV2023/html/Zhi_LivelySpeaker_Towards_Semantic-Aware_Co-Speech_Gesture_Generation_ICCV_2023_paper.html},
	doi = {10.1109/ICCV51070.2023.01902},
	booktitle = {2023 {IEEE}/{CVF} {International} {Conference} on {Computer} {Vision} ({ICCV})},
	author = {Zhi, Yihao and others},
	year = {2023},
}

@inproceedings{liu_semges_2025,
	title = {{SemGes}: {Semantics}-aware {Co}-{Speech} {Gesture} {Generation} using {Semantic} {Coherence} and {Relevance} {Learning}},
	url = {http://arxiv.org/abs/2507.19359},
	booktitle = {2025 {IEEE}/{CVF} {International} {Conference} on {Computer} {Vision} ({ICCV})},
	author = {Liu, Lanmiao and Ghaleb, Esam and Özyürek, Aslı and Yumak, Zerrin},
	year = {2025},
	note = {arXiv:2507.19359 [cs.CV]},
}

@misc{rosenthal_signature_2026,
	title = {{SiGnature}: {Explicit} {Motion} {Diffusion} for {Stylized} {Semantic} {Gesture} {Generation}},
	url = {http://arxiv.org/abs/2606.15889},
	author = {Rosenthal, Adi and Koren, Tomer and Shaked, Nadav and Friedman, Doron and Shamir, Ariel},
	month = jun,
	year = {2026},
	note = {arXiv:2606.15889 [cs.CV]},
}

@inproceedings{liu_learning_2022,
	title = {Learning {Hierarchical} {Cross}-{Modal} {Association} for {Co}-{Speech} {Gesture} {Generation}},
	url = {https://openaccess.thecvf.com/content/CVPR2022/html/Liu_Learning_Hierarchical_Cross-Modal_Association_for_Co-Speech_Gesture_Generation_CVPR_2022_paper.html},
	doi = {10.1109/CVPR52688.2022.01021},
	booktitle = {2022 {IEEE}/{CVF} {Conference} on {Computer} {Vision} and {Pattern} {Recognition} ({CVPR})},
	author = {Liu, Xian and others},
	year = {2022},
}

@incollection{tevet_motionclip_2022,
	address = {Cham},
	series = {Lecture {Notes} in {Computer} {Science}},
	title = {{MotionCLIP}: {Exposing} {Human} {Motion} {Generation} to {CLIP} {Space}},
	volume = {13682},
	url = {https://www.ecva.net/papers/eccv_2022/papers_ECCV/html/4022_ECCV_2022_paper.php},
	doi = {10.1007/978-3-031-20047-2_21},
	booktitle = {Computer {Vision} – {ECCV} 2022},
	publisher = {Springer Nature Switzerland},
	author = {Tevet, Guy and Gordon, Brian and Hertz, Amir and Bermano, Amit H. and Cohen-Or, Daniel},
	year = {2022},
}

@inproceedings{bensabath_cross-dataset_2024,
	title = {A {Cross}-{Dataset} {Study} for {Text}-based {3D} {Human} {Motion} {Retrieval}},
	url = {http://arxiv.org/abs/2405.16909},
	doi = {10.1109/CVPRW63382.2024.00199},
	booktitle = {2024 {IEEE}/{CVF} {Conference} on {Computer} {Vision} and {Pattern} {Recognition} {Workshops} ({CVPRW})},
	author = {Bensabath, Léore and Petrovich, Mathis and Varol, Gül},
	year = {2024},
}

@inproceedings{wang_aligning_2025,
	title = {Aligning {Human} {Motion} {Generation} with {Human} {Perceptions}},
	url = {https://proceedings.iclr.cc/paper_files/paper/2025/hash/c129741a2451e5fefe447591e39de30e-Abstract-Conference.html},
	booktitle = {The {Thirteenth} {International} {Conference} on {Learning} {Representations} ({ICLR})},
	author = {Wang, Haoru and others},
	year = {2025},
}

@inproceedings{zheng_judging_2023,
	title = {Judging {LLM}-as-a-{Judge} with {MT}-{Bench} and {Chatbot} {Arena}},
	url = {http://arxiv.org/abs/2306.05685},
	booktitle = {Advances in {Neural} {Information} {Processing} {Systems} ({Datasets} and {Benchmarks} {Track})},
	author = {Zheng, Lianmin and others},
	year = {2023},
}

@inproceedings{suresh_semantic_2026,
	title = {Semantic {Motion} {Anchors}: {Bridging} {Motion} and {Meaning} in {Co}-{Speech} {Gestures}},
	url = {http://arxiv.org/abs/2605.30608},
	author = {Suresh, Varsha and others},
	month = may,
	year = {2026},
	booktitle = {Advances in {Neural} {Information} {Processing} {Systems}},
}

@article{lucking_data-based_2013,
	title = {Data-based analysis of speech and gesture: the {Bielefeld} {Speech} and {Gesture} {Alignment} corpus ({SaGA}) and its applications},
	volume = {7},
	url = {https://doi.org/10.1007/s12193-012-0106-8},
	doi = {10.1007/s12193-012-0106-8},
	number = {1-2},
	journal = {Journal on Multimodal User Interfaces},
	author = {Lücking, Andy and Bergmann, Kirsten and Hahn, Florian and Kopp, Stefan and Rieser, Hannes},
	year = {2013},
	pages = {5--18},
}

@inproceedings{he_masked_2022,
	title = {Masked {Autoencoders} {Are} {Scalable} {Vision} {Learners}},
	booktitle = {Proceedings of the {IEEE}/{CVF} {Conference} on {Computer} {Vision} and {Pattern} {Recognition} ({CVPR})},
	author = {He, Kaiming and Chen, Xinlei and Xie, Saining and Li, Yanghao and Doll{\'a}r, Piotr and Girshick, Ross},
	year = {2022},
}
}
\clearpage
\setcounter{page}{1}
\maketitlesupplementary
\appendix
\section{Overview of Appendix}
\label{app:overview}

This appendix provides details of the data and method, the other scorers, additional experiments, qualitative results and ablations. Sec.~\ref{app:datamethod} describes the data (reconstruction, splits, gesture timing and the benchmark samples), how many references a sample needs, the training of the judge, the inputs we give the generators, and how we compare two generators, including the effect of inference seeds. Sec.~\ref{app:prompts} gives the details and prompts of the other scorers. Sec.~\ref{app:additional} reports additional experiments: the judge's accuracy on words close in meaning, the human study, unseen words, the retrained TMR, why the vision-language models fail, whether the format and style of generated motion explain the low scores, SemTalk and RAG-Gesture, SemTalk retrained on more data, words missing from the generators' training speech, and other ways of scoring a sample. Sec.~\ref{app:wordcurves} shows how the judge scores the teaser sample over time, and Sec.~\ref{app:ablations} gives ablations of the encoder, the negatives and the number of cross-dataset sentences.

\section{Data and Method Details}
\label{app:datamethod}

\subsection{Data}
\label{app:data}

\paragraph{Reconstruction.} We use Multi-HMR for \grw since it outputs \smplx, the body model of \beat and of the generators. For the hands, we use HaMeR to match \seamless, so that both video datasets share the same hand reconstruction.

\paragraph{Splits.} Tab.~\ref{tab:splits} gives the clips in each split. About three quarters of each dataset's clips with a gesture train the judge, 5\% to 7\% form the development set and 13\% to 18\% form the test set. We hold out \grw videos, \seamless participants and \beat recordings, so no test clip shares a video, participant or recording with the training data. Only the \grw and \seamless development clips select the checkpoint. Tab.~\ref{tab:acc} and the benchmark use only test clips, both as scored clips and as references. A further 1,180 development clips of held-out \seamless participants are not used.

\begin{table}[h]
\centering
\footnotesize
\setlength{\tabcolsep}{3pt}
\begin{tabular}{@{}lccc@{}}
\toprule
Dataset & Train & Development & Test \\
\midrule
\grw & 11,785 (78\%) & 827 (5\%) & 2,579 (17\%) \\
\quad without a gesture & 5,483 & 484 & 1,903 \\
\seamless & 10,276 (75\%) & 903 (7\%) & 2,497 (18\%) \\
\beat & 12,424 (81\%) & 866 (6\%) & 1,955 (13\%) \\
\quad beat gesture only & -- & -- & 3,120 \\
\bottomrule
\end{tabular}
\caption{\textbf{Splits of the judge's data.} Clips with a gesture for the word, with each split's share of the dataset's clips with a gesture. \grw also has clips where the speaker says the word without a gesture, and \beat's test recordings also have clips with only a beat gesture. Held out by video (\grw), participant (\seamless) and recording (\beat).}
\label{tab:splits}
\end{table}

\paragraph{Gesture timing.} \grw clips are also 4\,s long. In our \grw training data, gestures last 1.5 s (median), and 98\% start before the word. In \grw, 99\% of the annotated gestures start before their word, 89\% within 1\,s, and all of them overlap the word span (Sec.~\ref{sec:method:scoring}). In \beat, 96\% start within 1\,s before the word, and 99\% overlap the span. Gestures also continue after their word. For real gestures in \grw, about a fifth of the five highest frames fall after the word ends.

\paragraph{Shared words.} The datasets share 160 words between \seamless and \beat, 89 between \grw and \beat, and 28 between \seamless and \grw.

\paragraph{Benchmark samples.} In \beat, we cut the official test recordings into 4-s clips and keep those in which the marked word is spoken. In \grw, we drop 14 samples where the dataset's word time differs from a Whisper~\cite{radford_robust_2023} transcript by more than 1 s, since the word then falls outside its span. A sample has 1.3 (\grw), 1.1 (\seamless) and 1.9 (\beat) scored words on average. \beat's pronouns also occur in most of its sentences, so its samples have more scored words. In \grw, the candidate samples are 1,000 held-out clips drawn at random, and references come from all held-out \grw clips of the word. Tab.~\ref{tab:windows} summarizes the benchmark per dataset.

\begin{table*}[t]
\centering
\footnotesize
\setlength{\tabcolsep}{4pt}
\begin{tabularx}{\textwidth}{@{}lcccccXX@{}}
\toprule
Dataset & Words & Samples & \begin{tabular}[c]{@{}c@{}}Samples\\per word\end{tabular} & \begin{tabular}[c]{@{}c@{}}References\\per word\end{tabular} & \begin{tabular}[c]{@{}c@{}}In training\\speech\end{tabular} & Kind of words & Examples \\
\midrule
\grw & 104 & 606 & 6 (3--9) & 16 & 62\% & concrete, easy to depict: shapes, sizes, directions, actions & above, circle, balance, catch, five \\
\seamless & 101 & 1,099 & 10 (5--21) & 10 & 32\% & highlighted words and phrases, incl.\ emotions and abstract ideas & a handful of, agreement, askew, miniature \\
\beat & 28 & 443 & 12 (4--69) & 13 & 89\% & mostly pronouns and intensifiers & me, you, my, very, all, not \\
\bottomrule
\end{tabularx}
\caption{\textbf{The benchmark per dataset.} Per-word numbers are medians (range). In training speech is the share of words spoken by \beat speaker 2, the training speaker of nine generators. Of the 221 words, 10 are shared by \grw and \seamless, 2 by \grw and \beat, and only ``high'' by all three.}
\label{tab:windows}
\end{table*}

\paragraph{Number of references.}\label{app:refcount} With few references, a sample's win rate is noisy, and the benchmark's confidence interval widens. We measure this on the 32 \grw words with at least 21 references (185 samples). For each count $K$, we draw $K$ references per sample at random, recompute the win rates and the 95\% bootstrap interval of the benchmark score over words (one sample per word), and repeat the draw 100 times (200 for the spread of a single sample's win rate). Tab.~\ref{tab:refcount} shows the result with the ground-truth motion as the scored clip. $K = 8$ is the smallest count at which the interval is at most 10\% wider than with all references. The same holds with six of the ten generators as the scored clip (ratios of 1.06 to 1.09 at $K = 8$). CaMN, RAG-Gesture, StreamTalk and MIBURI are slightly above 10\% at 8 references (1.11 to 1.14) and below it at 12. \seamless has no word with 21 references and \beat has only three, so we measure on \grw only.

\begin{table}[t]
\centering
\footnotesize
\setlength{\tabcolsep}{5pt}
\begin{tabular}{@{}rccc@{}}
\toprule
References & SD of a sample's & Interval & Ratio to all \\
per sample & win rate & width & references \\
\midrule
1 & 0.363 & 0.331 & 1.57 \\
2 & 0.251 & 0.282 & 1.34 \\
3 & 0.202 & 0.256 & 1.22 \\
5 & 0.151 & 0.238 & 1.13 \\
8 & 0.112 & 0.226 & 1.07 \\
12 & 0.084 & 0.220 & 1.05 \\
20 & 0.048 & 0.213 & 1.01 \\
all & -- & 0.211 & 1.00 \\
\bottomrule
\end{tabular}
\caption{\textbf{Effect of the number of references} on the 32 \grw words with at least 21 references, with the ground-truth motion as the scored clip. SD: standard deviation of one sample's win rate over 200 random draws of the references. Interval width: width of the benchmark's 95\% bootstrap interval over words, averaged over 100 draws.}
\label{tab:refcount}
\end{table}

\subsection{Judge Training}
\label{app:training}

\paragraph{Pooling during training.} At test time, the clip score is the mean of the five highest frame scores in the word span (Eq.~\eqref{eq:clip}). During training, we instead use a smooth maximum over all $T$ frames of the training clip, $S = \tau_p \log \frac{1}{T} \sum_{t=1}^{T} e^{s(\mathbf{z}_t, \mathbf{e})/\tau_p}$ with $\tau_p = 0.07$. With this pooling, every frame contributes to the score, and the frames with the highest scores contribute most.

\paragraph{Loss weights.} Weighting both directions of the contrastive loss equally ($\lambda = 1$ in Eq.~\eqref{eq:conboth}) gives the same results as $\lambda = 0.5$, and dropping the reverse direction ($\lambda = 0$) makes the judge slightly worse.

\paragraph{Clips without a gesture.} Each training batch has 192 clips with a gesture. For the sigmoid loss (Eq.~\eqref{eq:sig}), we add 48 \grw clips where the speaker says the labelled word without a gesture, each with its own sentence as a negative. \beat and \seamless clips without a gesture are not used in training, and only form the no-gesture floor (Sec.~\ref{sec:method:ser}).

\paragraph{Augmentation and ensembling.} During training, we mirror clips left to right with probability 0.5. We do not mirror clips of words such as ``left'' and ``right'', since their meaning depends on the side (0.3\% of the training clips). The final judge averages five models trained with different seeds.

\subsection{Generator Inputs}
\label{app:inputs}

Each generator receives 8\,s of the sample's audio (6\,s of speech and 2\,s of silence), and the transcript if it accepts text. We score the 4\,s of motion that line up with the speech, \ie, the same 4\,s as the ground-truth motion. Generated motion also carries a constant offset in posture from human motion (\eg, from retargeting or a different rest pose). Before scoring, we thus shift each source's mean posture to the mean posture of the dataset's human motion, using only that source's own clips, so that the judge compares movement and not a fixed difference in posture. All \grw human clips use HaMeR hands, as in training.

\subsection{Comparing Two Generators}
\label{app:pairs}

We test whether two generators differ with a paired bootstrap over words and judge models. Let $v_{g,w,k}$ be the win rate of generator $g$ on word $w$ under judge model $k \in \{1,\dots,5\}$, averaged over the word's samples. The out-of-domain score of $g$ is
\begin{equation*}
s_g = \frac{1}{2}\sum_{D} \frac{1}{|W_D|}\sum_{w \in W_D} \frac{1}{5}\sum_{k=1}^{5} v_{g,w,k},
\end{equation*}
where $D$ runs over \grw and \seamless, and $W_D$ holds the benchmark words of $D$ (104 for \grw and 101 for \seamless). For two generators $g$ and $h$, we test the difference $\Delta_{gh} = s_g - s_h$.

\paragraph{Paired bootstrap.} In each of $B = 2000$ rounds $b$, we draw $|W_D|$ words with replacement in each dataset and five judge models with replacement, and we recompute $s^{(b)}_g$ for every generator from these draws. All generators use the same draws in a round, so $\Delta^{(b)}_{gh} = s^{(b)}_g - s^{(b)}_h$ keeps the pairing. The interval on a difference is therefore tighter than the intervals on the two scores in Fig.~\ref{fig:rank}, since
\begin{equation*}
\operatorname{Var}(\Delta_{gh}) = \operatorname{Var}(s_g) + \operatorname{Var}(s_h) - 2\operatorname{Cov}(s_g, s_h),
\end{equation*}
and the covariance is positive when both generators are scored on the same words by the same judge models.

\paragraph{Correction for 55 pairs.} The 11 generator rows give $\binom{11}{2} = 55$ pairs. With $\alpha = 0.05$ and a Bonferroni correction, the interval of each pair runs from the $\alpha/110$ to the $1-\alpha/110$ quantile of $\Delta^{(b)}_{gh}$, \ie, from the 0.045th to the 99.955th percentile. Two generators differ when this interval excludes zero.

\paragraph{Comparison with the floors.} We compare each generator with each floor by a paired bootstrap over words ($B = 2000$), which draws the same words for the generator and the floor and uses the mean of the five judge models. With a Bonferroni correction for the 11 generator rows, each interval runs from the 0.23rd to the 99.77th percentile, and a generator is above a floor when its interval excludes zero.

\paragraph{Threshold in SER.} Each pair has its own interval. The threshold in Sec.~\ref{sec:rq3} is the median half-width over the 55 pairs, 0.032 win rate (0.020 to 0.042 across pairs). We convert it to SER with the slope of the SER at the mean generator win rate $\bar{s} = 0.22$,
\begin{equation*}
\left.\frac{d\,\text{SER}}{d s}\right|_{\bar{s}} = \frac{400}{\ln 10 \cdot \bar{s}(1-\bar{s})} \approx 1000,
\end{equation*}
so 0.032 win rate corresponds to about 32 SER. Out of domain, 8 pairs clear their interval. RAG-Gesture with retrieval beats the five lowest generators, and MIBURI loses to the four highest. All other pairs, \eg, SemTalk against DisCo, are ties. On \beat alone (28 words, $\bar{s} = 0.32$, a slope of about 800), the median half-width is 0.060 win rate, or 48 SER, and 10 pairs clear their interval. There, CaMN, GestureLSM and RAG-Gesture without retrieval also beat MIBURI, and GestureLSM and RAG-Gesture without retrieval beat EMAGE.

\paragraph{Judge models.} Resampling the judge models widens the intervals only slightly. With the words resampled alone, the median half-width out of domain is 0.030 (30 SER) and 9 pairs differ. A judge made of a single model gives 0.039 (39 SER) and 6 pairs, so averaging five models brings the interval close to the bound set by the words.

\paragraph{Inference seeds.}\label{app:seeds} GestureLSM, SynTalker, StreamTalk, MIBURI and RAG-Gesture sample random noise, so their output changes with the seed. EMAGE, CaMN, DisCo and SemTalk are deterministic, and MambaTalk changes only slightly between runs on the GPU. We therefore generate all 2,148 samples twice more, with two new seeds, or as two reruns for MambaTalk. Each generator's SER changes by 2 to 7 points out of domain and by 1 to 19 points on \beat, well below the 32 points that separate two generators. The order of the generators stays the same (Spearman $\rho$ of 0.99 out of domain and 0.98 on \beat), and no generator rises above the no-gesture floor out of domain at any seed. The mean over the three seeds again separates 8 of the 55 pairs. Only one pair changes, since MIBURI no longer loses to SynTalker, and RAG-Gesture with retrieval now beats StreamTalk. SynTalker is above the other-word floor only for the first seed, so we do not count this result as robust. Averaging seeds barely narrows the pairwise threshold (32.3 to 31.1 SER). The threshold mostly reflects how much the gap between two generators changes from word to word, and a new seed changes each clip far less.

\section{Details and Prompts of the Other Scorers}
\label{app:prompts}

\paragraph{Scorer details.} We compare the judge with four kinds of existing scorers, all on the same clips. TMR~\cite{petrovich_tmr_2023} is a text-to-motion retrieval model, which encodes a clip and a text separately and scores the clip by the cosine similarity between the two. The released TMR was trained by its authors on HumanML3D action descriptions~\cite{guo_generating_2022} and sees only the body. We also train TMR on the judge's training clips from all three datasets, with the finger joints added, both from scratch and fine-tuned from the released model.

FGD features~\cite{yoon_speech_2020} are the latent features of the motion autoencoder used for FGD, and the kinematic statistics are 38 hand-crafted measures per clip (\eg, wrist speed, wrist height and the distance between the hands). Neither reads text, so both score a clip by its distance to the closest held-out gesture for the word by another person.

CLIP ViT-L/14~\cite{radford_learning_2021} and X-CLIP~\cite{ni_expanding_2022} are image--text and video--text models. For both, we render the motion as a grey avatar in 16 frames of 336\,px. The score is the cosine similarity between these frames and a text that names the marked word and its sentence. Lastly, two vision-language models, Qwen2-VL-7B~\cite{wang_qwen2-vl_2024} and Qwen3.8-27B, watch the same renders. The model is asked whether the gesture expresses the meaning of the marked word in its sentence for each clip. The score is the probability that the model answers yes rather than no.

We use CLIP, X-CLIP and the vision-language models as released, without training them on gesture data. We then adjust the scores of CLIP and X-CLIP in the same way as the judge's scores (Sec.~\ref{sec:method:scoring}).

In all prompts, $w$ is the marked word and $u$ is the transcript of the sample.

\paragraph{TMR.} We give the released TMR the following text. The retrained versions instead see the sentence with its marked word tagged, as in the judge's training data.

\exbox{promptbox}{TMR}{a person makes a hand gesture that means ``$w$'' while saying ``$u$''.}

\paragraph{CLIP and X-CLIP.} We use the first text below, and the second for the version with the word alone. With the word alone, CLIP and X-CLIP reach 0.546 and 0.527 on \grw.

\exbox{promptbox}{CLIP and X-CLIP}{a 3D avatar making a hand gesture for the word ``$w$'' while saying ``$u$''\\[3pt]
a 3D avatar making a hand gesture for the word ``$w$''}

\paragraph{Vision-language models.} After the 16 frames, we ask the question below. The score is $P(\text{Yes})/(P(\text{Yes})+P(\text{No}))$ for the first answer token, with thinking off for Qwen3.8.

\exbox{promptbox}{Vision-language models}{The video shows a 3D avatar making co-speech hand and arm gestures (the face is static and there is no audio). While gesturing, the speaker says: ``$u$''. Does the gesture express the meaning of the word ``$w$'' in this sentence? Answer Yes or No.}

With examples in the prompt, we first write the header below. Each example video is followed by its labelled question, and the test video comes after ``Test video:'', followed by the question above.

\exbox{promptbox}{Vision-language models, with examples}{Below are example videos of a 3D avatar making co-speech hand and arm gestures (the face is static and there is no audio), each with the correct answer, followed by a test video.\\[3pt]
\emph{[example video $i$]} Example $i$: Does the gesture express the meaning of the word ``$w$''? Answer: Yes \emph{(or No)}\\[3pt]
\emph{[test video]} Test video: \emph{[question above]}}

\section{Additional Experiments}
\label{app:additional}

\subsection{Judge Accuracy}
\label{app:judgeacc}

\paragraph{Distinguishing close meanings.} \Rwa pairs the marked word with another word picked at random. The two words usually have little in common, so the choice is easy. We therefore repeat the test with the other word drawn from the 5\% closest in meaning, by the cosine similarity of the two words in the same text-embedding space as the adjusted score (Sec.~\ref{sec:method:scoring}). \Rwa then drops from 83.1\% to 69.9\% on \grw, and reaches 67.2\% on \seamless and 62.1\% on \beat, against 50\% chance. Some of these closest words are near-synonyms that people show with the same gesture (\eg, ``connect'' and ``join''), so part of the drop is not an error.

\paragraph{Choosing among more than two sentences.} We also ask the judge to pick a clip's own sentence out of 2, 4 and 10 sentences. It is right 84.7\%, 69.2\% and 50.3\% of the time on \grw, against 50\%, 25\% and 10\% chance.

\subsection{Human Study}
\label{app:human}

\paragraph{Design.} Three raters compared 150 pairs drawn at random from the \grw benchmark samples. Of our three datasets, only \grw has natural gestures recorded in the wild and labelled by people, as \seamless participants act out a highlighted word and most \beat gestures have low semantic relevance~\cite{avidan_beat_2022}. The clips are silent. The two clips of a pair are shown side by side on the same avatar, at half speed and aligned on the onset of the marked word, while the sentence lights up word by word. For each pair, the raters chose the clip that shows the marked word better, or answered that neither or both show it. In 80 pairs, a clip of RAG-Gesture with retrieval, SemTalk, GestureLSM or MIBURI (20 each) faces a reference for the same word. In 20 pairs, the ground-truth motion faces a reference, and in 20 pairs, a SemTalk clip faces a clip of one of the other three generators. 15 pairs put a reference against a gesture for another word as an attention check, and 15 pairs repeat a generator--reference pair to test consistency.

\paragraph{Agreement.} For each rater, we take the majority of the other two raters on the pairs where they pick a side, and leave out ties. We compare both the judge and the rater with this majority (Tab.~\ref{tab:human}). The judge agrees with the raters almost as often as they agree with each other, on generated clips (79\% vs.\ 83\%) and on all pairs (77\% vs.\ 83\%). On the 20 SemTalk pairs, both agree in 87\%. With all four answers, including neither and both, the three raters agree with a Fleiss' $\kappa$ of 0.37, as they often differ on whether a pair is a tie.

\begin{table}[t]
\centering
\footnotesize
\begin{tabular}{@{}lcc@{}}
\toprule
Pairs & Judge & Third rater \\
\midrule
Generated clip vs.\ reference & 0.79 ($\kappa$ 0.57) & 0.83 ($\kappa$ 0.66) \\
All pairs & 0.77 ($\kappa$ 0.54) & 0.83 ($\kappa$ 0.65) \\
SemTalk vs.\ reference & 0.87 & 0.87 \\
\bottomrule
\end{tabular}
\caption{\textbf{Agreement with the majority of two raters} on the pairs where they pick a side. $\kappa$: Cohen's kappa.}
\label{tab:human}
\end{table}

\paragraph{Is the judge biased toward human motion?} If the judge preferred human motion regardless of what it shows, it would rate generated clips lower than people do. It does not. On the 95 pairs of a generated clip and a reference, people give the generated clips a win rate of 0.24 [0.19, 0.29], with neither and both counted as half a win, and the judge gives the same clips a win rate of 0.23 [0.18, 0.29] against all references for the word. The judge also prefers the generated clip slightly more often than people do (26\% of the pairs vs.\ 16\% of the answers that pick a side, difference $+0.06$ [$-0.05$, $+0.17$]). Most of its disagreements with people are pairs where it prefers the generated clip and people prefer the reference. As people choose the reference in most pairs, we report Cohen's $\kappa$ next to the agreement (Tab.~\ref{tab:human}).

\paragraph{What people prefer.} The ground-truth motion beats a reference with a win rate of 0.58 [0.45, 0.69]. For two generated clips, people answer neither in 55\% of the cases, against 7\% for the ground-truth motion and a reference. The four generators do not differ significantly, with win rates of 0.19 to 0.29.

\paragraph{Checks.} In the attention check, 78\% of the answers that pick a side choose the gesture for the word (67\% to 92\% per rater). On the repeated pairs, raters give the same answer in 64\% of the cases.

\subsection{Unseen Words}
\label{app:unseen}

\begin{table}[t]
\centering
\footnotesize
\setlength{\tabcolsep}{2.5pt}
\begin{tabular}{@{}lccc@{}}
\toprule
Words & Retrained & Full & Difference \\
\midrule
Removed (35) & 0.764 & 0.844 & $-0.080$ [$-0.107$, $-0.056$] \\
Other (66) & 0.817 & 0.827 & $-0.010$ [$-0.014$, $-0.006$] \\
All (115) & 0.792 & 0.829 & $-0.036$ [$-0.048$, $-0.026$] \\
\bottomrule
\end{tabular}
\caption{\textbf{\Rwa on unseen words.} \Rwa on \grw of a judge retrained without 35 random test words and their close synonyms (three seeds), against the judge trained on all words. Other excludes 6 synonyms of removed words and 8 words absent from training. All includes them.}
\label{tab:abl_heldout}
\end{table}

We remove 35 random \grw test words from all training data, together with their inflections and close synonyms, and retrain the judge with three seeds. This removes 502 marked words and 15\% of the training clips. On the 35 words, the retrained judge still picks the right gesture 76.4\% of the time [72.5, 80.1] (Tab.~\ref{tab:abl_heldout}). The judge trained on all words reaches 84.4\% on the same words. On the other words, accuracy drops by only 1 point (81.7\% against 82.7\%). Seeing a word in training therefore helps, but the judge also recognizes gestures for words it has never seen.

The judge's accuracy on a word does not depend on how often the word occurs in training (Spearman $|\rho| \le 0.31$, not significant in any dataset).

\subsection{Retrained TMR}
\label{app:tmr}

The released TMR fails mostly because of its training data. It learns to match motion with action descriptions, which do not say which gesture shows which word. Retrained on the same word-labelled gesture clips as our judge, TMR improves from 0.517 to 0.769 on \grw (0.759 when fine-tuned).

Our judge is still 6 pp better than the retrained TMR, and this gap comes from its design. TMR compares one embedding of the whole clip with one embedding of the text, so a short gesture has little effect on the clip's embedding. In contrast, our judge scores each frame against the marked word and keeps the mean of the five highest frames (Sec.~\ref{sec:method:judge}), so the rest of the clip does not dilute a short gesture.

\subsection{Why the Vision-Language Models Fail}
\label{app:vlm}

\newcommand{\vlmok}[1]{\textcolor[rgb]{0.11,0.47,0.22}{\textbf{#1}}}
\newcommand{\vlmno}[1]{\textcolor[rgb]{0.70,0.09,0.17}{\textbf{#1}}}

\paragraph{Zero-shot prompting.} Two vision-language models, Qwen2-VL-7B~\cite{wang_qwen2-vl_2024} and Qwen3.8-27B, watch renders of the motion and answer whether the gesture expresses the marked word in its sentence (App.~\ref{app:prompts}). Used as released, they are slightly above chance, at 0.560 (Qwen2-VL) and 0.574 (Qwen3.8) on \rwa for \grw (Tab.~\ref{tab:vlm}). Their chain of thought shows that they describe the motion but expect the most literal depiction of the word, such as a rotating hand for ``turn'', so they reject many real gestures (see below).

\begin{table}[t]
\centering
\footnotesize
\setlength{\tabcolsep}{4pt}
\begin{tabular}{@{}lcc@{}}
\toprule
Scorer & Matching & Detection \\
\midrule
Judge (ours) & \textbf{0.831} & \textbf{0.817} \\
Qwen2-VL-7B~\cite{wang_qwen2-vl_2024} & 0.560 & 0.610 \\
\quad with examples of the word & 0.560 & 0.539$^*$ \\
\quad with examples of another word & 0.534$^*$ & 0.568$^*$ \\
Qwen3.8-27B & 0.574 & 0.630 \\
\quad with examples of the word & 0.625$^*$ & 0.650 \\
\quad with examples of another word & 0.587 & 0.623 \\
\bottomrule
\end{tabular}
\caption{\textbf{\Rwa and \gd of vision-language models} on all \grw test words (same clips as Tab.~\ref{tab:acc}). With examples, the prompt first shows four labelled videos of other people. Rows with examples of the word use the 105 words with enough examples. $^*$Significantly different from the same model without examples (paired, corrected for 12 comparisons).}
\label{tab:vlm}
\end{table}

\paragraph{Few-shot prompting.} We also test few-shot prompting, where the prompt first shows four labelled videos of other people, two with a gesture for the marked word and two with a gesture for another word. As a control, the four videos instead show an unrelated word. The examples do not change Qwen2-VL on \rwa ($-0.004$ [$-0.031$, $+0.023$]) and lower its \gd by 0.072 [0.041, 0.105]. Qwen3.8 improves by 0.049 [0.024, 0.070] with examples of the word and does not change with examples of an unrelated word ($+0.010$, not significant). With the examples, Qwen3.8 scores 0.625, which is 0.206 below the judge (all intervals are corrected for the 12 comparisons).

\paragraph{Pairwise prompting.} We also show both clips of a pair at once and ask in which video the gesture expresses the marked word. On a subsample of the \grw pairs, both models do worse than with one clip at a time, at 0.52 to 0.54 on \rwa, and prefer one position, \eg, Qwen3.8 answers ``A'' 82\% of the time.

\begin{figure*}[t]
\centering
\includegraphics[width=\textwidth]{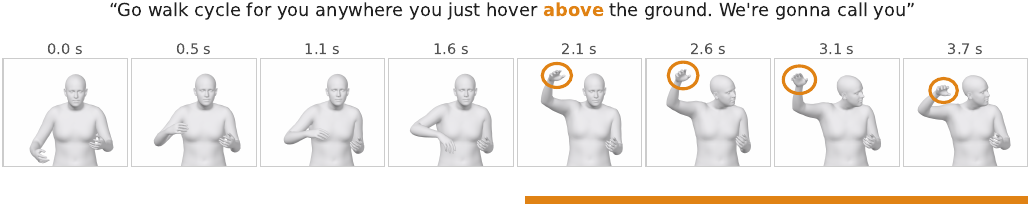}\\[3pt]
\footnotesize
\begin{tabularx}{\textwidth}{@{}p{0.29\textwidth}lXl@{}}
\toprule
 & Answer & From its reasoning (sampled run) & All four runs \\
\midrule
Qwen3.8: Does the gesture express ``above''? & \vlmok{Yes} & ``the arm steadily rises, ending with the hand held high, well above the head'' & Yes 4 \\
Qwen3.8: Which word: explode, turn, above, deep or separate? & \vlmok{above} & ``hand raised to a high position with an open palm'' & above 4 \\
Our judge: same five words & \vlmok{above} & ranks the gesture above all 20 gestures for other words on this sentence & -- \\
\bottomrule
\end{tabularx}
\caption{\textbf{Qwen3.8-27B with thinking on, and our judge, on a held-out \grw gesture for ``above''.} Both score the gesture on the sentence above the frames, which comes from another video. We show 8 of the 16 frames the model watches. This clip has no annotated gesture span, so we mark the frames in which the hand is raised above the shoulder (orange bar) and circle the raised hand. In the table, we show the model's answers to the yes/no question and to the choice among five words (in the order the model saw them). For each answer, we quote its reasoning in the sampled run and give its answers over all four runs (greedy and sampled decoding, each with a full-body and an upper-body camera). The last row shows our judge's choice among the same five words, on the same motion. Here the gesture looks like the textbook form of the word, and the model is right in every run.}
\label{fig:vlm_above}
\end{figure*}

\begin{figure*}[t]
\centering
\includegraphics[width=\textwidth]{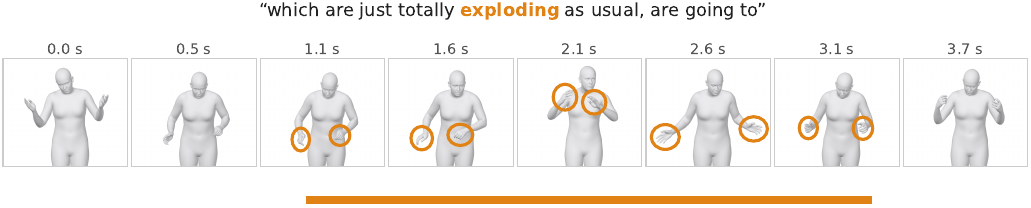}\\[3pt]
\footnotesize
\begin{tabularx}{\textwidth}{@{}p{0.29\textwidth}lXl@{}}
\toprule
 & Answer & From its reasoning (sampled run) & All four runs \\
\midrule
Qwen3.8: Does the gesture express ``explode''? & \vlmno{No} & ``open-palm, shrug-like and explanatory movements \dots{} rather than an iconic `bursting' motion'' & No 3, Yes 1 \\
Qwen3.8: Which word: bye, separate, deep, above or explode? & \vlmok{explode} & ``both arms suddenly fling outward, fully extended with fingers splayed'' & explode 2, separate 2 \\
Our judge: same five words & \vlmok{explode} & ranks the gesture above all 20 gestures for other words on this sentence & -- \\
\bottomrule
\end{tabularx}
\caption{\textbf{Qwen3.8-27B and our judge on a gesture for ``explode''}, as in Fig.~\ref{fig:vlm_above}. The circles mark the hands during the annotated gesture (orange bar). The speaker brings the hands together at the chest and then flings both arms wide. The model describes this movement when it chooses among five words. However, when we ask about ``explode'' directly, it calls the movement shrug-like, and its answers change across runs.}
\label{fig:vlm_explode}
\end{figure*}

\begin{figure*}[t]
\centering
\includegraphics[width=\textwidth]{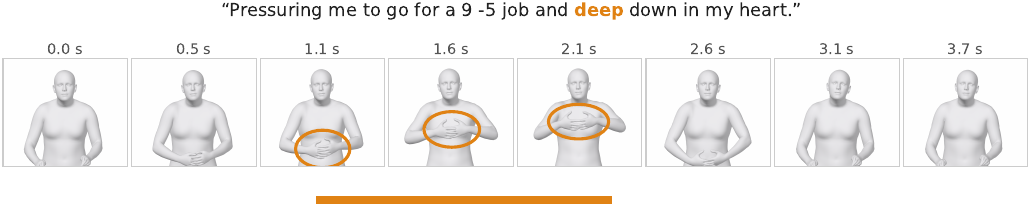}\\[3pt]
\footnotesize
\begin{tabularx}{\textwidth}{@{}p{0.29\textwidth}lXl@{}}
\toprule
 & Answer & From its reasoning (sampled run) & All four runs \\
\midrule
Qwen3.8: Does the gesture express ``deep''? & \vlmok{Yes} & ``hands moving from the hips up into the chest and then traveling downward along the torso'' & Yes 3, No 1 \\
Qwen3.8: Which word: separate, deep, flow, bye or explode? & \vlmno{separate} & ``hands first come together \dots{} then the two hands move apart to either side'' & flow 2, separate 2 \\
Our judge: same five words & \vlmok{deep} & ranks the gesture above 19 of the 20 gestures for other words on this sentence & -- \\
\bottomrule
\end{tabularx}
\caption{\textbf{Qwen3.8-27B and our judge on a gesture for ``deep''}, as in Fig.~\ref{fig:vlm_above}. The circles mark the hands during the annotated gesture (orange bar), in which the hands come together and rise to the chest. The model accepts the gesture for ``deep''. However, when it chooses among five words, it reads the hands returning to rest as ``separate'' (or picks ``flow'').}
\label{fig:vlm_deep}
\end{figure*}

To see why the vision-language models stay close to chance, we turn on thinking for Qwen3.8 and read its reasoning on seven held-out \grw gestures. For each word of a small pilot set, we take the held-out gesture that our judge scores highest for the word, \ie, a gesture the judge reads clearly. We ask the model three questions about each clip, \ie, to describe what the hands and arms do (without the word), a yes/no question close to the one in App.~\ref{app:prompts}, and which of five words the gesture depicts (the marked word and four other words of the set, drawn at random and shuffled). The three questions are given below. We ask each question four times, with greedy and with sampled decoding (the model's own sampling settings, up to 16,000 tokens), and with a full-body and an upper-body camera. Note that these renders use the Multi-HMR hands instead of HaMeR, so they differ slightly from the renders in Tab.~\ref{tab:vlm}. We only look at seven clips, and so we treat them as examples of how the model fails rather than as a measurement. On the same motion, our judge picks the right word among the same five words for all three clips in Figs.~\ref{fig:vlm_above} to~\ref{fig:vlm_deep}, and it ranks each gesture above 19 or 20 of the 20 gestures for other words. However, these clips were chosen as gestures the judge reads clearly.

\exbox{promptbox}{Probe: describe the motion}{The video shows a 3D avatar making co-speech hand and arm gestures (silent video; the facial expression does not change). Describe, step by step over time, what the hands and arms do: their positions, hand shapes, and the direction of each movement.}

\exbox{promptbox}{Probe: yes/no}{The video shows a 3D avatar making co-speech hand and arm gestures (silent video; the facial expression does not change). While gesturing, the speaker says: ``$u$'' Does the gesture express the meaning of the bracketed word ``$w$'' as it is used in this sentence? Answer Yes or No.}

\exbox{promptbox}{Probe: choose among five words}{The video shows a 3D avatar making co-speech hand and arm gestures (silent video). While making this gesture the speaker says one of these words: ``$w_1$'', ``$w_2$'', ``$w_3$'', ``$w_4$'', ``$w_5$''. Which word does the gesture depict? Explain briefly, then end with the word alone on the last line.}

In the yes/no question, $u$ is the sentence with $w$ in brackets.

We find that the model mostly sees the motion, but it does not connect the motion to the word. For instance, without the word, it describes the ``deep'' clip as both hands meeting at the belly, rising to the chest and returning to the hips, which matches the frames (Fig.~\ref{fig:vlm_deep}). However, it says yes to the gesture in only 16 of 28 answers (seven clips, four runs) and picks the right word in 10 of 28 (about 6 by chance). Its answer for the same clip also changes across runs.

Its reasoning shows three patterns. First, the model expects a textbook form of the word and rejects gestures that do not match it. For instance, it rejects the ``flow'' gesture because it ``does not depict a continuous, directional, stream-like motion'', and the ``turn'' gesture because it has ``no twisting or rotating hand/forearm motion''. Speakers rarely make the textbook form, so the model rejects many real gestures. When a gesture does match it, the model accepts it in every run (\eg, the raised hand for ``above'', Fig.~\ref{fig:vlm_above}). Second, the model describes the same frames differently for each question. In the ``explode'' clip, the speaker brings the hands together at the chest and then flings both arms wide (Fig.~\ref{fig:vlm_explode}). When we ask whether the gesture expresses ``explode'', the model describes ``shrug-like and explanatory movements'' and answers no. But when we ask it to choose among the five words, it describes the arms flinging outward and picks ``explode''. Third, the model picks ``separate'' for most two-handed movements (15 of 28 answers). Hands move apart in almost any co-speech gesture, so this word often seems to fit. In the ``deep'' clip, for instance, it calls the hands going back to rest ``separate'' (Fig.~\ref{fig:vlm_deep}). Overall, our results suggest that the models can see where the hands go, but they do not understand what the gesture means. Reasoning does not help here. The model seems to settle on an answer first and then describe the motion to match it.

\subsection{Format and Style of Generated Motion}
\label{app:format}

\begin{table}[t]
\centering
\footnotesize
\setlength{\tabcolsep}{4pt}
\begin{tabular}{@{}lcc@{}}
\toprule
& Generator & Real gesture, encoded \\
Generator & output & and decoded by the generator \\
\midrule
EMAGE~\cite{liu_emage_2024} & 1224 & 1353 \\
MambaTalk~\cite{xu_mambatalk_2024} & 1243 & 1353 \\
GestureLSM~\cite{liu_gesturelsm_2025} & 1248 & 1375 \\
SynTalker~\cite{chen_enabling_2024} & 1220 & 1378 \\
SemTalk~\cite{zhang_semtalk_2025} & 1238 & 1413 \\
MIBURI~\cite{mughal_miburi_2026} & 1184 & 1449 \\
\bottomrule
\end{tabular}
\caption{\textbf{SER of generator output and of real gestures passed through the generator's encoder and decoder} (606 \grw samples, marked word). Unchanged real gestures score 1517, also after saving and loading like generator output. The other-word floor is 1221. EMAGE and MambaTalk share one encoder.}
\label{tab:roundtrip}
\end{table}

To address the concern that generated motion might score low just because it looks generated, we run two checks. First, we pass real gestures through the motion encoder and decoder of six generators. This loses some detail, but the gestures keep 45\% to 77\% of their lead over the other-word floor. They still score 111 to 265 SER above the generator's own output (Tab.~\ref{tab:roundtrip}). Second, we perturb a real gesture's movement to match EMAGE's faster hand and finger motion. The gesture still beats a gesture for another word changed in the same way ($+0.23$ win rate), and it scores higher than EMAGE's own output. Overall, neither the format nor the style of generated motion explains why generators score low.

\begin{figure*}[t]
\centering
\includegraphics[width=\textwidth]{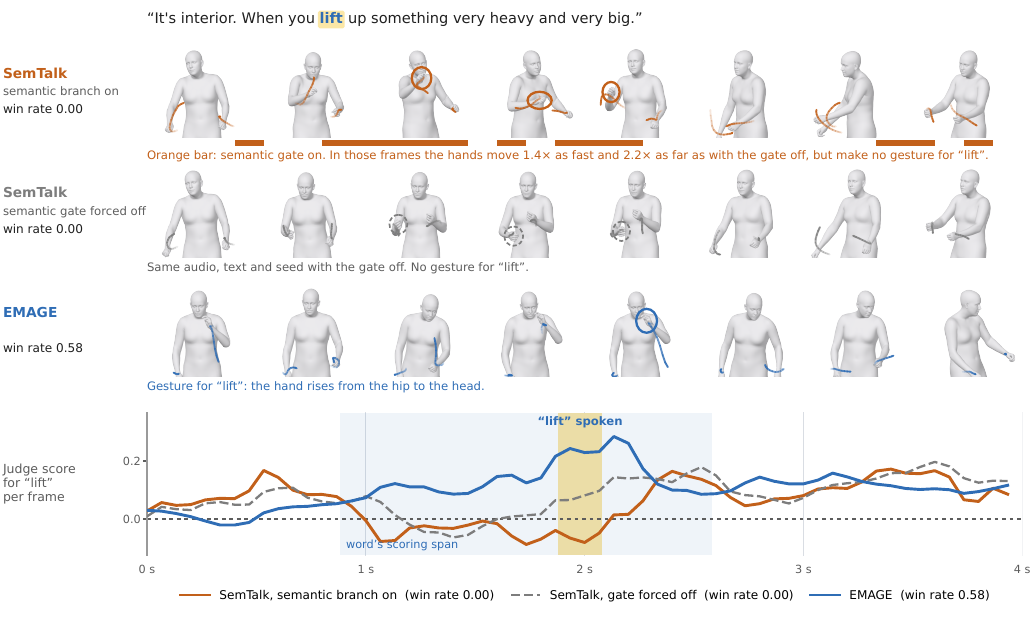}
\caption{\textbf{SemTalk emphasizes, while RAG-Gesture with retrieval gestures for the word.} SemTalk and RAG-Gesture on one \grw sample for ``long''. When its semantic gate is on (orange bar), SemTalk moves its hands faster and further than with the gate forced off, but neither clip gestures for the word. With retrieval, RAG-Gesture inserts a \beat gesture labelled ``long'' (blue bar), spreads both arms wide and beats all 18 references. Without retrieval, it makes no such gesture. Bottom: the judge's score for ``long'' at each frame, minus its mean over 40 unrelated sentences. Shaded: the word's scoring span.}
\label{fig:semtalk_qual}
\end{figure*}

\subsection{SemTalk and RAG-Gesture}
\label{app:semtalk}

\paragraph{RAG-Gesture.}\label{app:rag} RAG-Gesture with retrieval scores 35 SER above the same model without retrieval. It retrieves a gesture only when its \beat library has the marked word, which holds for 60\% of \grw and 40\% of \seamless samples, and on these samples retrieval adds 0.056 and 0.095 win rate (Fig.~\ref{fig:semtalk_qual} shows an example). Still, it stays about 200 SER below human motion. One reason is that it does not directly copy the retrieved gesture. It starts its diffusion from the gesture and guides only the first half of the denoising steps toward it, so its output mixes the retrieved gesture with its own motion. Another is that its library comes from \beat, where most gestures have low semantic relevance~\cite{avidan_beat_2022}, so even a gesture retrieved for the word can be less semantically expressive than the \grw and \seamless references.

\paragraph{SemTalk.} SemTalk ranks second, but its gain does not come from gestures for the word. Its semantic model is active at \beat's annotated meaningful gestures barely more often than chance (24\% vs.\ 21\%), and its joints there are no closer to the speaker's than EMAGE's. This fits its own claim of emphasis at selected frames rather than a gesture for the word. Fig.~\ref{fig:semtalk_qual} shows an example, where SemTalk moves its hands faster and further while its semantic gate is on, but does not gesture for the word.

\begin{figure*}[t]
\centering
\includegraphics[width=\textwidth]{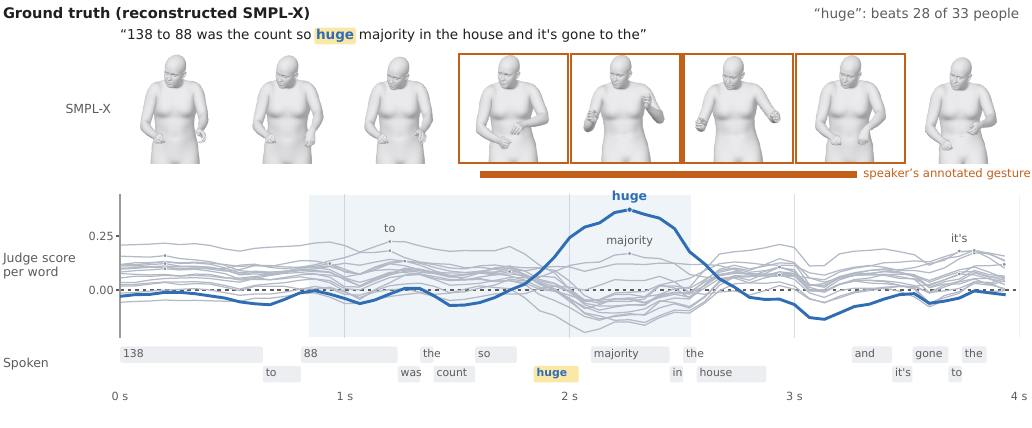}
\caption{\textbf{Judge scores over time for the ground-truth motion} of the teaser sample (Fig.~\ref{fig:teaser}). Top: the reconstructed SMPL-X motion every 0.5\,s. Orange: the gesture annotated in \grw. Lines: the judge's score for each word of the sentence at each frame, minus its mean over the word's 40 unrelated sentences, with ``huge'' in blue. Shaded: the span in which we score ``huge''. Dots: each word's highest frame. Bottom: when each word is spoken.}
\label{fig:wc_speaker}
\end{figure*}

\begin{figure*}[t]
\centering
\includegraphics[width=\textwidth]{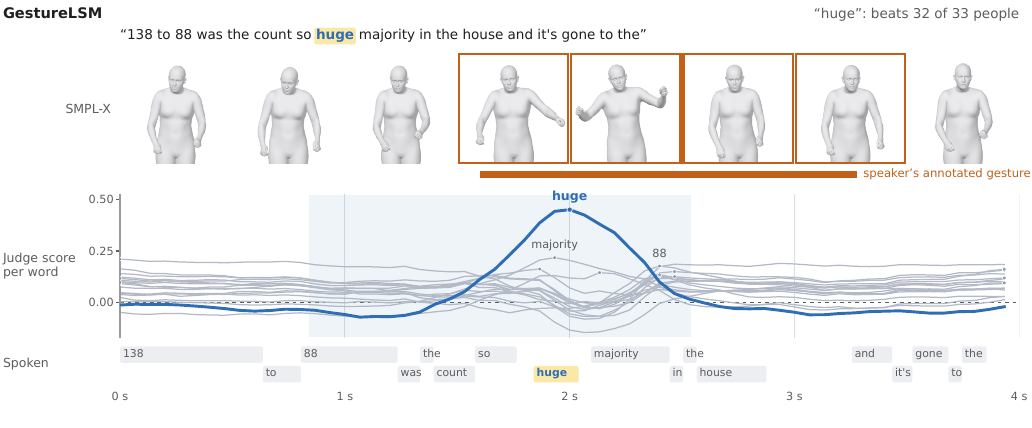}
\caption{\textbf{Judge scores over time for GestureLSM's clip} of the same sample, as in Fig.~\ref{fig:wc_speaker}. The orange bar marks the speaker's annotated gesture.}
\label{fig:wc_gesturelsm}
\end{figure*}

\begin{figure*}[t]
\centering
\includegraphics[width=\textwidth]{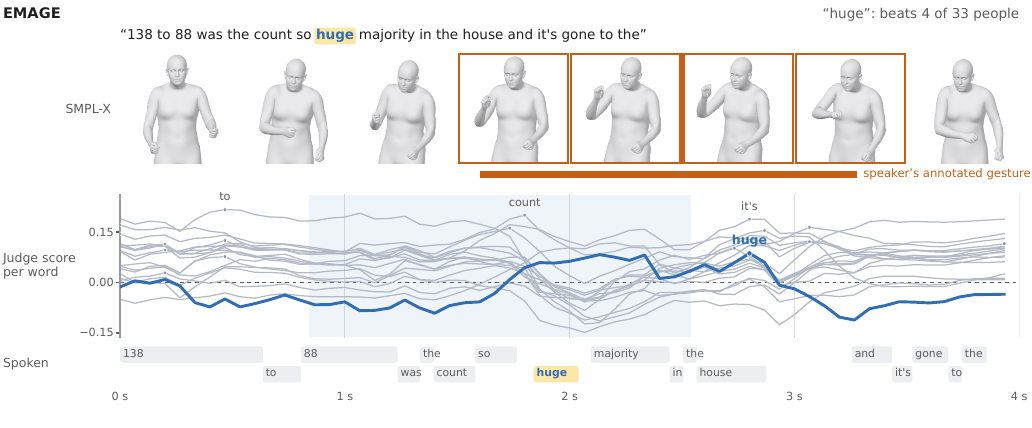}
\caption{\textbf{Judge scores over time for EMAGE's clip} of the same sample, as in Fig.~\ref{fig:wc_speaker}.}
\label{fig:wc_emage}
\end{figure*}

\begin{figure*}[t]
\centering
\includegraphics[width=\textwidth]{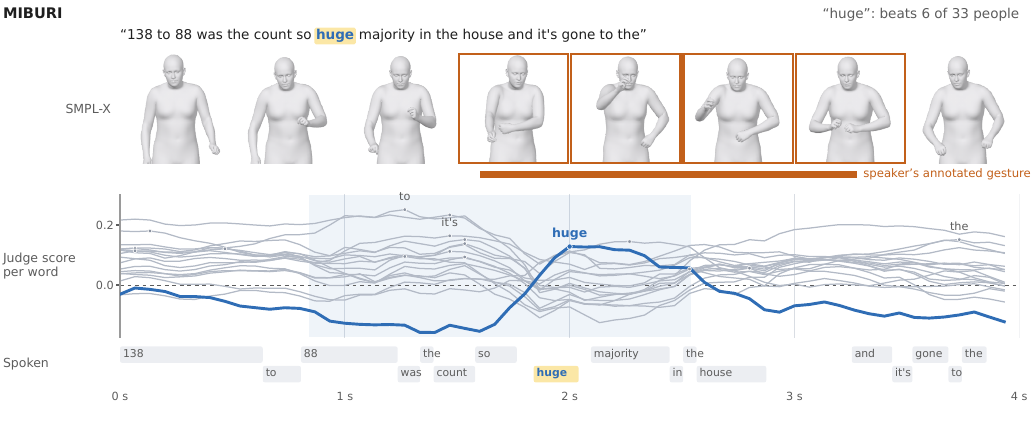}
\caption{\textbf{Judge scores over time for MIBURI's clip} of the same sample, as in Fig.~\ref{fig:wc_speaker}.}
\label{fig:wc_miburi}
\end{figure*}

\subsection{Training SemTalk on More Data}
\label{app:retrain}

SemTalk is trained on about 1.4\,h of \beat speaker 2, so its low SER could come from too little training data rather than from its method. We therefore train it from scratch on 63\,h of \grw and \seamless, 43 times as much data, with the training code of its authors. The data are half of the \grw videos and \seamless participants in the judge's training data, and contain none of the benchmark's videos or participants. Since the judge was trained on these clips, it could favor a generator trained on them, so we also score with a judge trained without them (five seeds, otherwise the same recipe). With this judge, the retrained SemTalk scores 1303 SER out of domain, against 1291 for the released model and 1288 for the no-gesture floor. Neither difference is significant ($+0.012$ [$-0.009$, $+0.032$] and $+0.009$ [$-0.024$, $+0.043$] win rate), and our judge gives the same result ($+0.003$ and $+0.001$). On \beat, the retrained model scores 1351 against 1361 for the released one. More data therefore does not make SemTalk gesture for the word. However, we trained its motion compressors for fewer iterations than its recipe, and its rule of keeping the checkpoint with the lowest FID picked the semantic model after its first epoch.

\subsection{Unfamiliar Words}
\label{app:unfamiliar}

Many benchmark words never occur in the generators' training speech (Tab.~\ref{tab:windows}). On \seamless, generators score above the other-word floor only on words that occur in the training transcripts of \beat speaker 2 ($+0.059$ win rate, against $0.000$ on the other words; difference $+0.060$ [$+0.020$, $+0.100$]). On \grw, the difference goes the same way but is not significant ($+0.017$ [$-0.006$, $+0.039$]). Human motion shows no such difference, as it scores within 0.01 win rate on the two groups in both datasets. Therefore, the familiar words are not easier in themselves. Overall, words missing from the generators' training speech explain only a small part of the gap.

\subsection{Scoring a Sample}
\label{app:window}

\begin{table}[t]
\centering
\footnotesize
\setlength{\tabcolsep}{4pt}
\begin{tabular}{@{}lccc@{}}
\toprule
Scoring & Ground truth & Generators & Floor \\
\midrule
\multicolumn{4}{@{}l}{\emph{GRW}} \\
Every word (ours) & 1505 & 1197--1270 & 1219 \\
Marked word & 1521 & 1192--1270 & 1217 \\
Best word & 1532 & 1234--1299 & 1247 \\
\multicolumn{4}{@{}l}{\emph{Seamless}} \\
Every word (ours) & 1509 & 1286--1333 & 1283 \\
Marked word & 1514 & 1280--1328 & 1283 \\
Best word & 1519 & 1300--1344 & 1293 \\
\bottomrule
\end{tabular}
\caption{\textbf{SER under three ways of scoring a sample.} SER of the ground-truth motion, the generators (range) and the other-word floor when we score every word with references (ours), only the marked word, or only each clip's best word.}
\label{tab:abl_window}
\end{table}

We also score only the marked word, or only each clip's best word. Both choices move all rows together (Tab.~\ref{tab:abl_window}). With the marked word, the ground-truth motion scores 1521 on \grw and 1514 on \seamless, and the generators score 1192 to 1270 and 1280 to 1328. With the best word, the ground-truth motion scores 1532 and 1519, and the generators score 1234 to 1299 and 1300 to 1344.

\section{Qualitative Results}
\label{app:wordcurves}

Figs.~\ref{fig:wc_speaker} to~\ref{fig:wc_miburi} show how the judge reads the teaser sample for the ground-truth motion and the three generators of Fig.~\ref{fig:teaser}. For every word of the sentence, we plot the clip's score at each frame minus its mean over the word's 40 unrelated sentences, so a line above zero means that the motion at that moment fits the word better than words in general. Only ``huge'' has references in this sample, so it is the only word that the benchmark scores. The other words show what the judge reads when it is asked about them.

\paragraph{Ground-truth motion.} The speaker spreads both hands apart at waist height during the annotated gesture, from 1.6\,s to 3.3\,s (Fig.~\ref{fig:wc_speaker}). The score for ``huge'' stays near zero before the gesture. It rises when the hands start to move apart, peaks at 0.37 at 2.3\,s, and falls back to zero by about 2.8\,s, when the hands return to rest. The peak comes 0.3\,s after ``huge'' is spoken, since the gesture continues after its word. This is why the word span extends 0.5\,s past the word. ``Huge'' reaches the highest peak of all 17 words, and no other word exceeds 0.23. ``Majority'' also rises during the gesture (0.17), likely because spreading the hands also fits a large amount. The clip beats 28 of the 33 references.

\paragraph{GestureLSM.} GestureLSM spreads both arms wide at about 1.7 to 2.3\,s, wider than the speaker (Fig.~\ref{fig:wc_gesturelsm}). Its score for ``huge'' rises from 1.6\,s, peaks at 0.45 at 2.0\,s, right on the word, and falls back to zero by about 2.6\,s. This peak is higher than the speaker's, and the clip beats 32 of the 33 references. As for the speaker, ``majority'' (0.22) and ``88'' (0.18) also rise during the gesture, but they stay far below ``huge''. However, this sample is an exception, as GestureLSM ranks 8th of 11 overall (Fig.~\ref{fig:rank}).

\paragraph{EMAGE.} EMAGE raises one hand toward its chest and face, but does not spread its hands (Fig.~\ref{fig:wc_emage}). Its score for ``huge'' stays close to zero and reaches only 0.08 inside the word span. Its highest frame (0.09, at 2.8\,s) falls after the span ends. In contrast, 14 other words reach a higher peak, \eg, ``to'' (0.22), ``count'' (0.20) and ``it's'' (0.19). Most words stay between 0 and 0.2 throughout the clip, so no word stands out. The judge thus reads the movement as fitting no word in particular. The clip beats only 4 of the 33 references.

\paragraph{MIBURI.} MIBURI also moves during the annotated gesture, but its hand goes to its face and then rests at its chest (Fig.~\ref{fig:wc_miburi}). Its score for ``huge'' is negative before the word, down to $-0.16$ at 1.4\,s. It then rises to 0.13 at 2.0\,s, right on the word. The timing is thus right, but the form is not. Eight other words reach a higher peak, \eg, ``to'' (0.25) and ``count'' (0.23), and the clip beats only 6 of the 33 references.

\paragraph{Summary.} All four clips move during the annotated gesture, but only the two that spread their hands score high for ``huge''. The judge thus responds to the form of a gesture, and not to the amount of movement. Additionally, the score for ``huge'' peaks inside the word span in three of the four clips. Lastly, in the two clips that spread their hands, words close in meaning, such as ``majority'', rise together with ``huge'', while the other words stay well below it.
\section{Ablations}
\label{app:ablations}

\begin{table}[t]
\centering
\footnotesize
\setlength{\tabcolsep}{4pt}
\begin{tabular}{@{}lccc@{}}
\toprule
& \multicolumn{3}{c}{Sentences from} \\
\cmidrule(l){2-4}
Judge & GRW & Seamless & BEAT2 \\
\midrule
\multicolumn{4}{@{}l}{\emph{GRW vs Seamless}} \\
w/o same-dataset neg. & 0.91 & 0.06 & 0.77 \\
w/o cross-dataset matches & 0.64 & 0.43 & 0.60 \\
Ours & 0.60 & 0.78 & 0.44 \\
\multicolumn{4}{@{}l}{\emph{GRW vs BEAT2}} \\
w/o same-dataset neg. & 0.85 & 0.70 & 0.27 \\
w/o cross-dataset matches & 0.71 & 0.71 & 0.61 \\
Ours & 0.70 & 0.80 & 0.69 \\
\multicolumn{4}{@{}l}{\emph{Seamless vs BEAT2}} \\
w/o same-dataset neg. & 0.55 & 0.98 & 0.05 \\
w/o cross-dataset matches & 0.67 & 0.81 & 0.41 \\
Ours & 0.72 & 0.70 & 0.71 \\
\bottomrule
\end{tabular}
\caption{\textbf{How often a clip from the first dataset beats a clip of the same word from the second, on sentences from each dataset} (columns). 0.5 means no preference. The judges are rows of Tab.~\ref{tab:ablation}.}
\label{tab:abl_dataset}
\end{table}

\begin{table}[t]
\centering
\footnotesize
\setlength{\tabcolsep}{2.5pt}
\begin{tabular}{@{}lccccc@{}}
\toprule
& \multicolumn{2}{c}{GRW} & Seamless & BEAT2 & Yes/no \\
\cmidrule(lr){2-3}
Sentences & Match. & Detect. & Match. & Match. & bal.\ acc. \\
\midrule
none & 0.811 & 0.795 & 0.788 & 0.674 & 0.703 \\
4 & 0.828 & 0.813 & \textbf{0.791} & \textbf{0.684} & 0.702 \\
8 (ours) & \textbf{0.829} & 0.814 & 0.789 & 0.677 & \textbf{0.707} \\
16 & 0.828 & \textbf{0.817} & 0.789 & 0.682 & 0.703 \\
\bottomrule
\end{tabular}
\caption{\textbf{Judge trained with different numbers of sentences} in the shared-words term, one marking the clip's word and the rest marking other words (3 seeds averaged, columns as in Tab.~\ref{tab:ablation}). None is the w/o cross-dataset matches row of Tab.~\ref{tab:ablation}.}
\label{tab:abl_crossk}
\end{table}

\subsection{Transformer Encoder}
\label{app:encoder}

We also replace our convolutional encoder with a transformer encoder with six layers and rotary positions, pretrained in the same way. It has four times as many parameters, but it is slightly worse on \grw ($-0.009$ [$-0.016$, $-0.003$]). The per-frame scoring therefore matters more than the backbone. On \grw, it reaches 0.819 on \rwa and 0.806 on \gd, against 0.829 and 0.814 for ours, and 0.778 on \seamless and 0.678 on \beat (3 seeds averaged).

\subsection{Negatives from Other Datasets}
\label{app:negatives}

We take a clip's negatives only from its own dataset (Sec.~\ref{sec:method:judge}). To see why, we test whether the judge's score depends on which dataset a sentence comes from, and not only on the gesture. For words that occur in the test data of two datasets, \eg, \seamless and \beat, we score a gesture from each dataset on the same sentence and check which one wins. With negatives from all three datasets, the clip from the sentence's own dataset wins 73\% to 98\% of the comparisons (Tab.~\ref{tab:abl_dataset}). For instance, \seamless clips beat \beat clips 98\% of the time on \seamless sentences, but only 5\% of the time on \beat sentences. With our training, this flip disappears, and \seamless clips beat \beat clips about equally often on both kinds of sentences (70\% and 71\%).

Connecting the datasets through their shared words also raises \rwa on \grw from 0.811 to 0.829, while \seamless and \beat stay about the same (Tab.~\ref{tab:abl_crossk}). However, one dataset's clips still score higher than another's on every sentence, \eg, \seamless clips over \beat clips. This can come from style or from more expressive gestures, so we compare each clip only with references from its own dataset.

\subsection{Number of Cross-Dataset Sentences}
\label{app:crossk}

The shared-words term scores a clip on eight sentences from another dataset, one marking its word and seven marking other words (Sec.~\ref{sec:method:judge}). We fixed this number by hand, so we also train with 4 and 16 sentences (three seeds each). The number barely matters (Tab.~\ref{tab:abl_crossk}). Every column changes by at most 0.007 compared with our 8 sentences, and \rwa on \grw changes by $-0.001$ [$-0.003$, $+0.001$] with 4 sentences and by $-0.000$ [$-0.003$, $+0.003$] with 16. In contrast, removing the term lowers \rwa on \grw by 0.018 [0.014, 0.022].

\end{document}